\pdfoutput=1
\documentclass[letterpaper]{article}
\usepackage[preprint]{aaai2027}
\usepackage[hyphens]{url}
\usepackage{graphicx}
\usepackage{natbib}
\usepackage{caption}
\usepackage{booktabs}
\usepackage{amsmath}
\usepackage{amssymb}
\usepackage{multirow}
\copyrighttext{Extended version of the paper accepted at AAAI-27, with the technical appendix.}

\title{CDO: Conditioning Deformation Operators for Adaptive Multi-Task Trajectory Generation}
\author{
    Yubo Dong\textsuperscript{\rm 1,2}\equalcontrib,
    Ziqin Xiong\textsuperscript{\rm 3,2}\equalcontrib,
    Jianan Li\textsuperscript{\rm 2},
    Penghui Yang\textsuperscript{\rm 4,2},\\
    Liansheng Wang\textsuperscript{\rm 2},
    Bin Zhao\textsuperscript{\rm 5,2},
    Peng Dong\textsuperscript{\rm 1}\corresponding,
    Zhigang Wang\textsuperscript{\rm 2}\corresponding
}
\affiliations{
    \textsuperscript{\rm 1}Shanghai Jiao Tong University\\
    \textsuperscript{\rm 2}Shanghai Artificial Intelligence Laboratory\\
    \textsuperscript{\rm 3}Fudan University\\
    \textsuperscript{\rm 4}East China University of Science and Technology\\
    \textsuperscript{\rm 5}Northwestern Polytechnical University\\
    \{dongyubo, dongpengkty\}@sjtu.edu.cn, 25113050146@m.fudan.edu.cn, wangzhigang@pjlab.org.cn
}
\newcommand{\bnum}[1]{{\boldmath$#1$}}

\begin{document}

\maketitle

\begin{abstract}

Multi-task trajectory generation is a fundamental challenge in robotics, as real-world robots must execute complex sequences of behaviors such as exploration, navigation, and dynamic obstacle avoidance. Yet the offline data available for this are mostly disjoint single-task fragments that lack any multi-task switching annotations, and exhaustively collecting datasets that cover the random combinations of tasks is impractical. Existing approaches infer the task and then switch among specialized policies or feed an inferred task token to a multi-task policy, thus depending on task labels and treating tasks as mutually exclusive. We instead make the network itself learn to adapt across tasks, without task-label supervision and without producing a task token to feed a downstream generator. We cast multi-task trajectory generation as conditioning deformation, continuously reshaping the geometry of the conditioning signal through a learned operator, so that adaptive behavior emerges from a single shared trajectory decoder without task labels, task tokens, or an external switching controller. A selective, ambiguity-gated modulation further lets the policy commit to a single behavior when the context is unambiguous and blend behaviors in transitional regions, yielding cross-task continuity such as goal-preserving dynamic avoidance. Across extensive simulation and real-robot experiments, our method outperforms various strong baselines while achieving transfer to physical robots without test-time tuning.
\end{abstract}

\begin{links}
    \link{Code}{https://github.com/clayearth/CDO}
\end{links}

\section{Introduction}
\label{sec:intro}

Trajectory generation lies at the core of enabling autonomous robots to operate reliably in the real world,
as robots must generate safe and efficient motions while adapting to uncertain and dynamic environments~\cite{gasparetto2012trajectory}.
In practice, a navigation behavior may need to be interrupted by an urgent dynamic obstacle avoidance maneuver,
and once resolved, return to navigation or switch to exploration.
Although it is feasible to train separate policies for individual tasks such as exploration \cite{miller2020mine},
navigation \cite{hoeller2024anymal}, or dynamic obstacle avoidance \cite{he2024agile},
deploying multiple task-specific policies with an additional high-level controller is costly, inflexible,
and difficult to scale. Therefore, a single unified policy that can handle multiple interleaved tasks is a promising direction. However, it is particularly difficult since collecting joint multi-task demonstrations is expensive, task interleaving is highly dynamic, and the resulting policy must simultaneously satisfy multiple competing requirements, such as trajectory safety and robot dynamics.

\begin{figure}[t]
    \flushright
    \includegraphics[width=\linewidth]{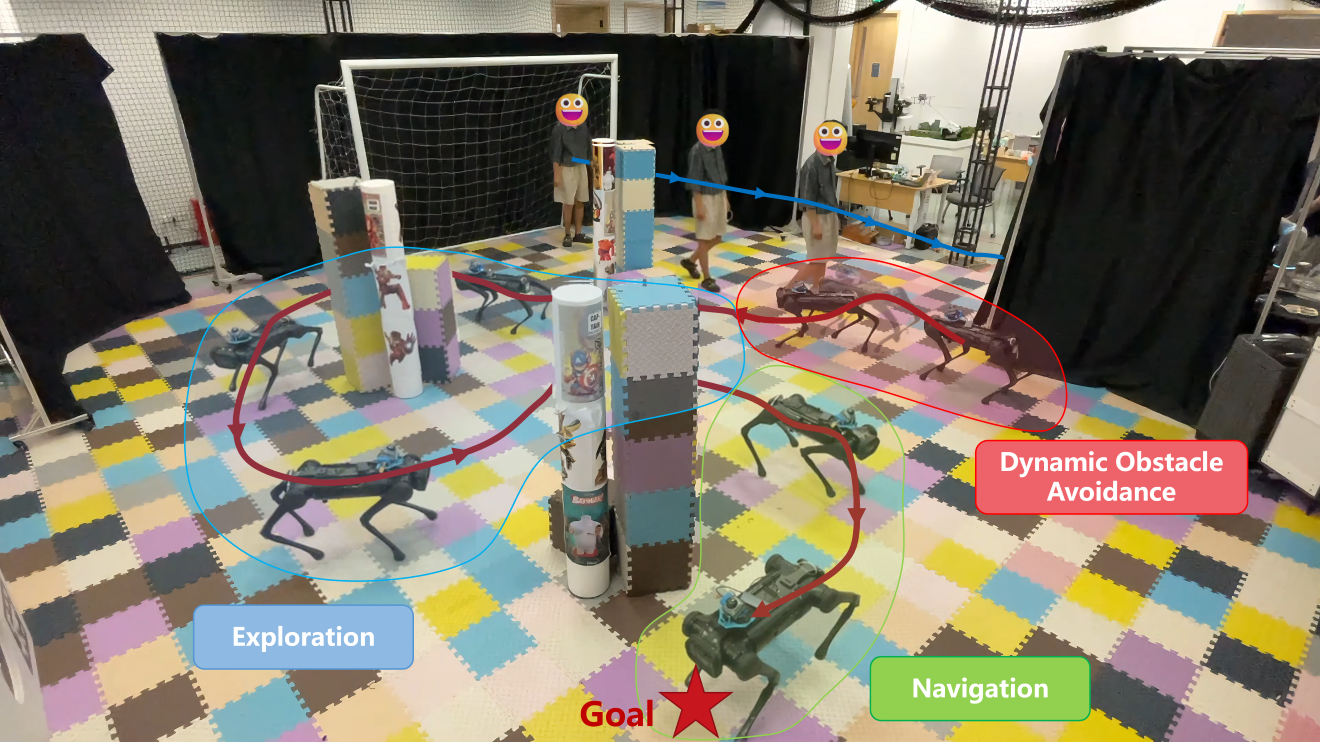}
    \caption{Our method generates multi-task trajectories adaptively that integrate exploration, navigation, and dynamic obstacle avoidance, and transfers to real-world robots directly.}
    \label{fig:main}
\end{figure}

In recent years, imitation learning (IL)\cite{zhang2023multi, foster2024behavior} and reinforcement learning (RL)\cite{kumar2020conservative, kostrikov2021offline, lillicrap2015continuous} have been widely applied to trajectory generation. IL and offline methods, however, depend on large-scale demonstrations that in practice consist of isolated single-task fragments, so composing them into interleaved behavior still requires an additional high-level controller. Online and hierarchical RL instead struggle with sparse long-horizon rewards and conflicting per-task gradients, and typically compose skills through explicit sub-goals or task switching\cite{nachum2018data, nayyar2025autonomous}. More recently, diffusion policies have become a powerful generative backbone for trajectory generation, capturing multi-modal action distributions and producing temporally consistent motions\cite{chi2023diffusion, janner2022planning}. Yet existing multi-task diffusion models still execute independent tasks or rely on task tokens and hand-designed switching rules\cite{he2023diffusion}.

We take a different perspective. Rather than \emph{switching} among task-specific policies, which presumes the active task can be cleanly separated, we observe that real multi-task execution exhibits continuous behavioral \emph{entanglement}, \emph{i.e.,} task boundaries are unobservable at decision time, and the correct action is often a mixture of competing objectives. We therefore model this entanglement through a \textbf{Conditioning Deformation Operator} (CDO), a learned operator that continuously reshapes the geometry of the conditioning signal so that different behavioral modes emerge from a diffusion-based trajectory decoder, while an ambiguity-gated modulation makes the deformation \emph{selective}, committing where the context is unambiguous and blending in transitional regions. Trained only on disjoint single-task fragments with no transition supervision, this design induces emergent cross-task coupling, \emph{e.g.}, avoidance maneuvers that stay aligned with the global goal, not isolated, hard-switched behaviors.

\begin{figure*}[t]
    \centering
    \includegraphics[width=1.0\linewidth]{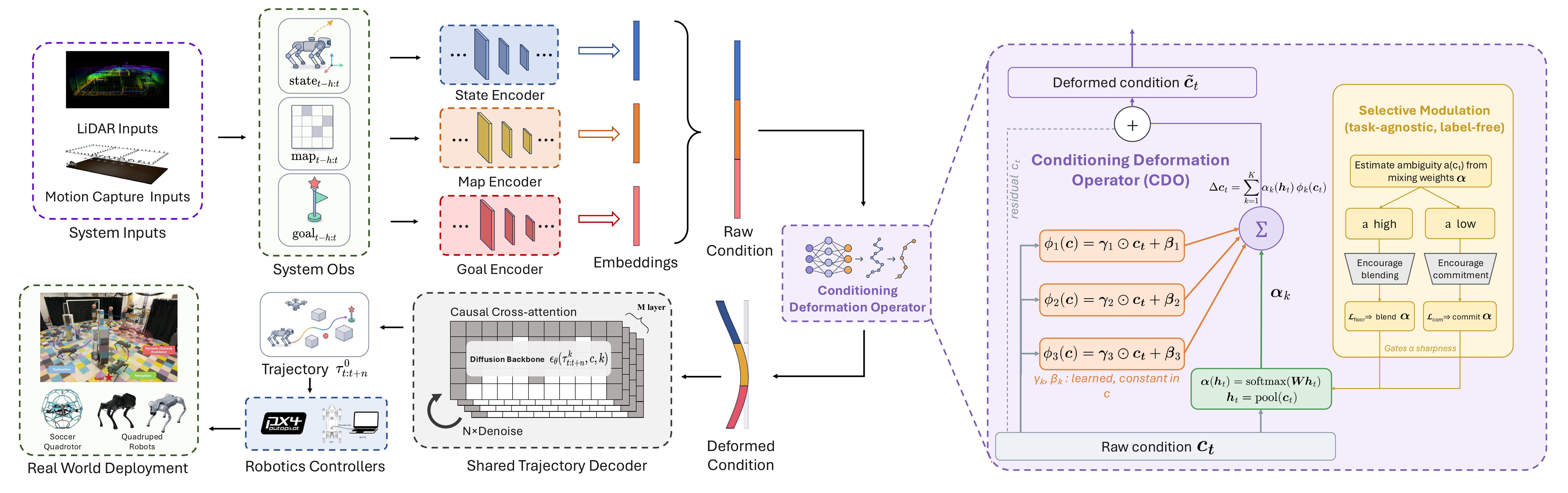}
    \caption{
    The Overall Pipeline of CDO. Best viewed when zoomed in.
    }
    \label{fig:Pipeline}
\end{figure*}

We validate the approach with extensive experiments in simulation and on real robots, showing robust performance on a complex task that simultaneously requires exploration, navigation, and dynamic obstacle avoidance (Fig.~\ref{fig:main}), together with a latency analysis confirming real-time operation.

Our key contributions are threefold:
\begin{itemize}

\item We recast multi-task trajectory generation as \emph{conditioning deformation}. Instead of inferring a task token and routing it to a downstream policy, a Conditioning Deformation Operator (CDO) is proposed, which learns a context-dependent modulation of the conditioning directly from disjoint, unlabeled single-task fragments so that multi-task behavior and its transitions emerge without task labels, tokens, or an external router.
\item We introduce a selective, ambiguity-gated modulation that makes the operator commit to unambiguous behavior and blend across transitional behavior. We show via causal ablations and behavioral analysis that this learned deformation can yield cross-task continuity, such as goal-preserving avoidance.
\item CDO surpasses strong offline, diffusion, online-RL, and hierarchical baselines, including same-backbone controls that isolate the deformation. It also transfers to physical robots without test-time tuning.
\end{itemize}

\section{Related Work}
Classical planners such as sampling-based methods (\emph{e.g.}, RRT \cite{lavalle1998rapidly}) and model predictive control \cite{garcia1989model} excel in structured environments but require accurate models and scale poorly to dynamic, multi-task scenarios. Learning-based methods relax these assumptions: offline and sequence-model policies learn from demonstrations \cite{zhang2023multi}, with multi-task variants built on conservative or implicit Q-learning \cite{kumar2020conservative, kostrikov2021offline} and prompt- or return-conditioned Decision Transformers \cite{chen2021decision, xu2022prompting}; online RL uses off-policy actor-critics \cite{lillicrap2015continuous, haarnoja2018soft} and multi-task routing such as soft modularization \cite{yang2020multi}; and hierarchical RL composes long-horizon behavior via goal-conditioned or option-based controllers \cite{nachum2018data, levy2019learning, nayyar2025autonomous}. These methods have advanced long-horizon trajectory generation \cite{he2024efficient}, yet largely share a \emph{switch-centric} assumption, treating a long task as separable sub-tasks to identify and switch between, which is fragile when sub-task boundaries are unobservable and the desired behavior mixes competing objectives.

Diffusion models provide a strong generative backbone for motion and policy learning \cite{ho2020denoising, janner2022planning}, capturing multi-modal action distributions and producing temporally consistent sequences \cite{chi2023diffusion}. Diffusion \emph{planners} inject task objectives at sampling time, \emph{e.g.}, cost gradients in Motion Planning Diffusion \cite{carvalho2023motion} and its ensemble-of-costs extension EDMP \cite{saha2024edmp}, while navigation-oriented variants such as NoMaD \cite{sridhar2024nomad}, DTG \cite{liang2024dtg}, and NaviDiffuser \cite{zhang2025navidiffuser} condition generation on goals, onboard perception, or objective weights; diffusion has also served as a planner and data synthesizer for multi-task RL \cite{he2023diffusion}. A closer thread \emph{composes} objectives by combining diffusion distributions, chaining skills, or searching over local modes at sampling time \cite{mishra2023generative, luo2025generative}; PoCo \cite{wang2024poco} composes diffusion policies trained on different domains, modalities, and tasks, and ComposableNav \cite{hu2025composablenav} composes separately learned motion primitives selected from an instruction. Unlike hard switching, these methods already blend behaviors; the objectives, policies, or primitives to be composed, however, are predefined and externally specified. These approaches also typically target a single task or short horizons. Another line adopts a mixture-of-experts formulation that assigns a policy or skill basis to each sub-task, yet still combines them through gating or routing driven by task labels, tokens, or sticky expert selection \cite{shazeer2017outrageously, hao2026abstracting}. In contrast, CDO learns the composition in conditioning space from unlabeled single-task fragments, with no predefined objective set, task tokens, or hand-designed composition rule.

\section{Problem Formulation}
\label{sec:problem}

\textbf{Problem Setting.}
We consider an agent that must execute temporally interleaved behaviors under a single policy, where the training data are disjoint single-task fragments. Each fragment demonstrates a single behavior, and there are no task labels, task tokens, or task-transition annotations. At deployment, behaviors appear in unknown, stochastic, and interleaved order, so the underlying task identity is latent and time-varying. The goal is to generate coherent long-horizon trajectories conditioned only on the recent context, without any explicit inference of the current task.

\textbf{Task Setting.}
We instantiate three sub-tasks as the objectives for multi-task trajectory generation, namely exploration, navigation, and dynamic obstacle avoidance, with static obstacle avoidance present in all three. The agent has only a local perception range and senses goals and obstacles within this region, reflecting realistic settings where global information is unavailable, such as search-and-rescue in disaster zones. These sub-tasks are temporally stitched into a single long-horizon complex task.

\textbf{Training Data.}
A trajectory is a sequence of states $\boldsymbol{\tau}=\{\boldsymbol{x_0},\boldsymbol{x_1},..., \boldsymbol{x_n}\}$, $\boldsymbol{x_i}=\{\boldsymbol{s},\boldsymbol{q}\}\in \mathbb{R}^7$, with position $\boldsymbol{s} \in \mathbb{R}^3$ and rotation quaternion $\boldsymbol{q}\in \mathbb{R}^4$.
We generate expert datasets for the three sub-tasks with optimization-based and RL-based methods; each sample pairs a condition $\boldsymbol{c}$ (the agent's state, a $10\times10$ local occupancy grid, and the goal location) with a desired trajectory $\boldsymbol{\tau}$. The data carries no flag or token for the sub-tasks, so the model must learn how to combine these behaviors from disjoint datasets.

\section{Method}
\label{sec:method}

\textbf{Framework Overview.}
We propose CDO, a framework that learns coherent multi-task trajectory generation from disjoint, unlabeled single-task fragments. Rather than inferring a task token and handing it to a downstream policy or an external controller, CDO learns a context-dependent modulation directly in conditioning space (Fig.~\ref{fig:Pipeline}). It comprises three jointly trained parts, (1) a \emph{shared trajectory decoder} common to all behaviors, (2) a \emph{conditioning deformation operator} that continuously reshapes the conditioning geometry along a learned basis, so distinct behavioral modes and their transitions emerge from the same decoder, and (3) a \emph{selective modulation} that sets how sharply to blend at each state, committing where the context calls for one behavior and blending where several are viable. No task labels, tokens, transition annotations, or routing controller are used at any stage.

\textbf{Shared Trajectory Decoder.}
\label{sec:decoder}
As a task-agnostic backbone, we adopt a conditional denoising model as a \emph{shared trajectory decoder}: starting from a Gaussian noise trajectory $\boldsymbol{\tau}^K$, it maps a conditioning signal $\boldsymbol{c}$ to a clean trajectory $\boldsymbol{\tau}^0$ through a sequence of denoising steps.
Following standard DDPM sampling~\cite{ho2020denoising}, at each step $k$ the network $\epsilon_\theta$ predicts the noise added to $\boldsymbol{\tau}^k$ and uses it to obtain $\boldsymbol{\tau}^{k-1}$; iterating from $\boldsymbol{\tau}^K$ recovers $\boldsymbol{\tau}^0$. As this sampling procedure is standard, we specify only the training objective: at time $t$, we minimize a reconstruction loss

\begin{equation} \label{eq2}
\mathcal{L}_{\text{reco}} = MSE\big(\boldsymbol{\epsilon},\, \epsilon_{\theta}(\boldsymbol{\tau}^k,\boldsymbol{c},k)\big),
\end{equation}
where $\boldsymbol{\tau}^k=\sqrt{\bar\alpha_k}\,\boldsymbol{\tau}^0+\sqrt{1-\bar\alpha_k}\,\boldsymbol{\epsilon}$ is the noised trajectory at step $k$, $\boldsymbol{\epsilon}\sim\mathcal{N}(\mathbf{0},\mathbf{I})$ the sampled noise, and $\bar\alpha_k$ the cumulative noise schedule (distinct from the mixing weights $\boldsymbol{\alpha}$ introduced below). The schedule and the diffusion decoder implementation details are given in Appendix~\ref{app:backbone}.

\textbf{Conditioning Deformation Operator.}
\label{sec:cdo}
The central question is how a \emph{single} policy can produce coherent multi-task behavior from disjoint single-task fragments when the underlying task is latent and unannotated. A common recipe first infers a task variable and then routes to a task-specific expert or head. We argue that such pipelines are ill-posed here, since task boundaries are not observable at decision time and the desired behavior at any instant is often a \emph{mixture} of competing objectives, \emph{e.g.}, evading an intruding obstacle while still progressing toward the goal, rather than a hard selection among them.

We therefore take a different route. Instead of identifying \emph{which} task is active, we learn to \emph{reshape the geometry of the conditioning signal} so that distinct behavioral modes emerge naturally from a shared trajectory decoder. Concretely, we introduce a \emph{Conditioning Deformation Operator} (CDO), $\mathcal{D}_\theta$, that maps a raw conditioning input to a deformed one,
\begin{equation}
\tilde{\boldsymbol{c}}_t = \mathcal{D}_\theta(\boldsymbol{c}_t),
\label{eq:cdo}
\end{equation}
where $\boldsymbol{c}_t$ aggregates the current state (including the goal when observed) and local-map encodings that summarize the exploration history through a persistent occupancy memory. It is the deformed conditioning $\tilde{\boldsymbol{c}}_t$ that drives the downstream decoder. $\mathcal{D}_\theta$ uses \emph{no} explicit task classifier, expert selection, or routing module; it continuously deforms the conditioning representation itself.

The operator comprises two tightly coupled and jointly trained components, a \emph{deformation field} that determines \emph{what} to blend by reshaping the conditioning along a learned basis, and a \emph{selective modulation} that self-learns \emph{how sharply} to blend at each state. Their combined effect produces the commit-within and blend-across behavior.

\textbf{Deformation Field.}
We first summarize the conditioning into a single context vector through a lightweight learned aggregator $f_\phi$, a pooling over the conditioning tokens followed by a residual MLP,
\begin{equation}
\boldsymbol{h}_t = f_\phi(\boldsymbol{c}_t),
\label{eq:ht}
\end{equation}
and express the deformation as a continuous mixture over a learnable bank of $K$ basis transformations,
\begin{equation}
\tilde{\boldsymbol{c}}_t = \boldsymbol{c}_t + \Delta \boldsymbol{c}_t,
\label{eq:cdo-field-1}
\end{equation}
\begin{equation}
\Delta \boldsymbol{c}_t = \sum_{k=1}^{K} \alpha_k(\boldsymbol{h}_t)\,\phi_k(\boldsymbol{c}_t),
\label{eq:cdo-field-2}
\end{equation}
where each basis $\phi_k$ captures a distinct behavioral prior (\emph{e.g.}, a navigation-, exploration-, or avoidance-oriented shaping of the conditioning), and the mixing coefficients are produced by a softmax over a learned linear projection of the context,
\begin{equation}
\boldsymbol{\alpha}(\boldsymbol{h}_t) = \mathrm{softmax}(\boldsymbol{W}\boldsymbol{h}_t), \quad \alpha_k \ge 0,\ \ \textstyle\sum_{k=1}^{K}\alpha_k = 1,
\label{eq:alpha}
\end{equation}
with $\boldsymbol{W}$ a learnable projection matrix.
Forming input-dependent weights $\boldsymbol{\alpha}$ over a bank of components echoes the mixture-of-experts idea \cite{shazeer2017outrageously}, but the components we mix are \emph{deformations of a single shared conditioning geometry}, not independent experts, so $\boldsymbol{\alpha}$ gives the coordinates of a continuous deformation and intermediate values yield \emph{blends}. The mixing mechanism itself also underlies FiLM-style modulation \cite{perez2018film} and soft routing; our novelty is what the mixing does here, a task-agnostic and ambiguity-gated selectivity over the shared conditioning geometry that needs no task identity, token, or external controller, in contrast to methods that first infer a task and then route. On top of this, from disjoint, unlabeled single-task fragments alone our method produces cross-task blending, which we test with controlled ablations. Label-free here means that no task-label supervision, token, or transition annotation is used; the task phase is largely recoverable from the raw observation (an MLP probe reaches $97.2\%$ balanced accuracy; see Appendix~\ref{app:probe}), so we do not claim that implicit phase inference is absent.

\textbf{Instantiation.}
We realize each basis as a feature-wise affine modulation of the conditioning, $\phi_k(\boldsymbol{c}) = \boldsymbol{\gamma}_k \odot \boldsymbol{c} + \boldsymbol{\beta}_k$, where $\boldsymbol{\gamma}_k, \boldsymbol{\beta}_k$ are learnable per-basis vectors (constant in $\boldsymbol{c}$) and a fixed scalar $s\!>\!0$ rescales the deformation, $\Delta\boldsymbol{c}_t \leftarrow s\,\Delta\boldsymbol{c}_t$, which scales but does not bound its magnitude (the norm penalty in Eq.~\eqref{eq:cdo-reg} keeps it small) and requires no architectural change to the decoder. The mixture in \eqref{eq:cdo-field-1} and \eqref{eq:cdo-field-2} is thus a context-dependent affine reshaping of the conditioning manifold. We treat $\{\phi_k\}$ as a learned coordinate system: the decomposition is identifiable only up to a re-mixing of the bases, so we attach no fixed task meaning to any individual $\phi_k$ and only encourage the bases to remain mutually distinct through a diversity penalty. Concretely, we penalize their pairwise alignment,
\begin{equation}
\mathcal{L}_{\text{div}} = \frac{1}{K(K-1)}\sum_{i\neq j}\big(\hat{\boldsymbol{\phi}}_i^{\top}\hat{\boldsymbol{\phi}}_j\big)^2,
\label{eq:div}
\end{equation}
where $\hat{\boldsymbol{\phi}}_k = \phi_k(\boldsymbol{c}_t)/\|\phi_k(\boldsymbol{c}_t)\|_2$ is the $\ell_2$-normalized output of basis $k$; the basis parameters are constant in $\boldsymbol{c}$, but the penalty acts on the transformed outputs $\phi_i(\boldsymbol{c}_t)$ averaged over the batch, keeping the bases distinct in effect.

The deformed conditioning is then consumed by the shared decoder $g_\theta(\cdot \mid \tilde{\boldsymbol{c}}_t)$, so the overall mapping is
$\boldsymbol{c}_t \xrightarrow{\ \mathcal{D}_\theta\ } \tilde{\boldsymbol{c}}_t \xrightarrow{\ g_\theta\ } \boldsymbol{\tau}_t$.

\textbf{Selective Modulation.}
\label{sec:selective}
Left unconstrained, the deformation field can degenerate: mixing weights that collapse to a one-hot code everywhere reduce CDO to hard task selection, while weights that stay diffuse everywhere over-blend and blur committed single-task execution. We instead want \emph{state-dependent} behavior, to \emph{commit} toward a near one-hot $\boldsymbol{\alpha}$ where one behavior is clearly appropriate and to \emph{blend} across bases in transitional or overlapping regions. The operator is never told which states are contested; it estimates this from the margin and sensitivity of its own mixing weights, acquiring cross-task blending even though the disjoint single-task training data contains no transitions to imitate.

\textbf{Task-Agnostic Ambiguity.}
We measure how ``contested'' a context is from the operator's own routing, with a lightweight proxy that needs no additional decoder sampling. Let $\alpha_{(1)}\!\ge\!\alpha_{(2)}$ be the two largest mixing weights at $\boldsymbol{c}_t$, and let $\boldsymbol{\alpha}^{(s)}$ be the weights obtained under $S$ small Gaussian perturbations of the conditioning, $\boldsymbol{c}_t+\sigma\boldsymbol{\xi}_s$ with $\boldsymbol{\xi}_s\sim\mathcal{N}(\mathbf{0},\mathbf{I})$. We set
\begin{align}
&a(\boldsymbol{c}_t) = \max\{a_{\text{mar}},\, a_{\text{mc}}\} \in [0,1], \label{eq:ambiguity}\\
&a_{\text{mar}} = \big[\tfrac{1-(\alpha_{(1)}-\alpha_{(2)})}{1-1/K}\big]_{0}^{1},\;\;
a_{\text{mc}} = \big[\tfrac{1}{\omega K}\textstyle\sum_{k}\operatorname{std}_{s}\alpha^{(s)}_k\big]_{0}^{1}, \nonumber
\end{align}
where $[\cdot]_{0}^{1}$ clips to $[0,1]$, $\operatorname{std}_{s}$ is the standard deviation over the $S$ perturbed evaluations, and $\omega$ is a fixed scale ($S\!=\!4$, $\sigma\!=\!0.05$). Thus $a$ is small when one basis clearly dominates and the mixture is insensitive to small context changes, and large in transition or overlap regions; no gradient flows through $a$.

\textbf{Ambiguity-Gated Selectivity.}
We turn $a(\boldsymbol{c}_t)$ into a symmetric, state-dependent pressure on $\boldsymbol{\alpha}$ through two complementary hinges gated by the \emph{same} signal. The first is an entropy floor that discourages over-commitment in proportion to how contested the context is,
\begin{equation}
\mathcal{L}_{\text{floor}} = a(\boldsymbol{c}_t)\,\big[\,H_0 - \mathcal{H}(\boldsymbol{\alpha})\,\big]_{+}^{2},
\label{eq:floor}
\end{equation}
and the second is a commitment term that, gated by the complementary weight $1-a(\boldsymbol{c}_t)$, drives $\boldsymbol{\alpha}$ toward a dominant basis where the context is unambiguous,
\begin{equation}
\mathcal{L}_{\text{commit}} = \big(1-a(\boldsymbol{c}_t)\big)\,\big[\,\kappa_0 - \textstyle\max_{k}\alpha_k\,\big]_{+}^{2},
\label{eq:commit}
\end{equation}
where $[\cdot]_{+}$ is the positive part, $\mathcal{H}(\boldsymbol{\alpha}) = -\sum_{k}\alpha_k \log \alpha_k$ the entropy of the mixing weights, $H_0$ a target entropy, and $\kappa_0$ a target dominance for the largest mixing weight. The two hinges are weighted by $a$ and $1-a$, so both act at intermediate ambiguity: as $a\!\to\!1$ the floor dominates, keeping the mixture soft and yielding a blend of behavioral modes, and as $a\!\to\!0$ the commitment term dominates, sharpening $\boldsymbol{\alpha}$ toward a single basis. Neither term references task identity, and both act \emph{only during training}: at deployment $\boldsymbol{\alpha}=\mathrm{softmax}(\boldsymbol{W}\boldsymbol{h}_t)$ is produced directly, with no ambiguity estimation, thresholding, or feedback in the loop.

\textbf{Learning Objective.}
We train the operator and the decoder jointly by minimizing
\begin{equation}
\mathcal{L} = \mathcal{L}_{\text{reco}}(\tilde{\boldsymbol{c}}_t) + \lambda\,\mathcal{L}_{\text{cdo}},
\label{eq:objective}
\end{equation}
where $\mathcal{L}_{\text{reco}}(\tilde{\boldsymbol{c}}_t)$ is the reconstruction loss of Eq.~\eqref{eq2}, now evaluated on the \emph{deformed} conditioning $\tilde{\boldsymbol{c}}_t$, and $\lambda>0$ weights the CDO regularizer. The regularizer gathers the terms introduced above together with a bounded-deformation penalty,
\begin{equation}
\mathcal{L}_{\text{cdo}} = \underbrace{\mu\,\|\Delta \boldsymbol{c}_t\|_2^2 + \nu\,\mathcal{L}_{\text{div}}}_{\text{regularity}} \;+\; \underbrace{\rho\,\mathcal{L}_{\text{floor}} + \eta\,\mathcal{L}_{\text{commit}}}_{\text{selectivity}},
\label{eq:cdo-reg}
\end{equation}
with non-negative weights $\mu,\nu,\rho,\eta$; these terms guard against runaway distortion, keep the bases distinct, and shape how sharply the mixture commits, none carrying task supervision.

\section{Experiments}
\label{sec:result}
We evaluate CDO in simulation and on real robots to answer four questions. 1) Trained only on disjoint, unlabeled single-task fragments, does CDO outperform offline, diffusion-based, online-RL, and hierarchical baselines on interleaved sub-tasks? 2) Does it produce goal- and exploration-preserving blended behavior rather than switching one task at a time? 3) Does it transfer to real robots in real time? 4) Does the learned deformation matter, and does its advantage persist out of distribution?

\subsection{Experimental Setup} \label{ID}

\begin{table*}[t]
    \centering
    \small
    \setlength{\tabcolsep}{2.5pt}

    \begin{tabular}{llccccc}
    \toprule
    \textbf{Family} & \textbf{Algorithm}
    & \textbf{Success Rate(\%)$\uparrow$}
    & \textbf{Success Count$\uparrow$}
    & \textbf{Static collision(\%)$\downarrow$}
    & \textbf{Dynamic collision(\%)$\downarrow$}
    & \textbf{Energy$\downarrow$} \\
    \midrule
    \multirow{4}{*}{Offline}
    & \textbf{MTDT}
    & $72.1 \pm 2.9$
    & $0.68 \pm 0.09$
    & $22.9 \pm 3.8$
    & $7.7 \pm 1.8$
    & $14.5 \pm 0.2$ \\

    & \textbf{PromptDT}
    & $78.0 \pm 3.4$
    & $0.82 \pm 0.07$
    & $18.9 \pm 3.0$
    & $6.3 \pm 1.2$
    & $30.4 \pm 0.3$ \\

    & \textbf{MTCQL}
    & $76.4 \pm 2.0$
    & $3.02 \pm 0.22$
    & $17.4 \pm 2.1$
    & $11.5 \pm 1.3$
    & $15.4 \pm 0.3$ \\

    & \textbf{MTIQL}
    & $58.0 \pm 3.6$
    & $0.68 \pm 0.06$
    & $28.1 \pm 5.6$
    & $24.8 \pm 2.5$
    & $25.2 \pm 0.6$ \\
    \midrule

    \multirow{6}{*}{Diffusion}
    & \textbf{NoMaD}
    & $72.3 \pm 2.9$
    & $2.45 \pm 0.18$
    & $24.1 \pm 1.7$
    & $6.6 \pm 2.7$
    & $9.3 \pm 0.1$
    \\

    & \textbf{MPD}
    & $76.8 \pm 2.1$
    & $3.35 \pm 0.17$
    & $19.3 \pm 0.8$
    & $6.4 \pm 2.5$
    & $23.0 \pm 0.2$ \\

    & \textbf{EDMP}
    & $79.0 \pm 1.8$
    & $3.61 \pm 0.16$
    & $16.0 \pm 1.8$
    & $5.9 \pm 1.2$
    & $22.6 \pm 0.1$ \\

    & \textbf{DTG}
    & $76.3 \pm 2.8$
    & $2.04 \pm 0.20$
    & $20.3 \pm 3.3$
    & $5.4 \pm 1.5$
    & $37.1 \pm 0.1$ \\
    & \textbf{FDP}
    & $87.2 \pm 1.0$
    & $2.94 \pm 0.31$
    & $7.7 \pm 0.9$
    & $6.1 \pm 1.5$
    & $39.1 \pm 0.0$ \\
    & \textbf{MoDE}
    & $72.7 \pm 2.2$
    & $3.26 \pm 0.20$
    & $24.0 \pm 1.9$
    & $5.9 \pm 1.3$
    & $21.2 \pm 0.3$ \\
    \midrule
    \multirow{3}{*}{Online RL}
    & \textbf{DDPG}
    & $78.8 \pm 14.2$
    & $0.06 \pm 0.04$
    & $10.0 \pm 14.9$
    & $17.9 \pm 12.5$
    & $24.6 \pm 1.3$ \\

    & \textbf{SAC}
    & $75.7 \pm 6.7$
    & $0.14 \pm 0.04$
    & $12.3 \pm 13.1$
    & $15.1 \pm 12.1$
    & $4.1 \pm 0.5$ \\

    & \textbf{Soft-Modularization}
    & $70.5 \pm 7.8$
    & $0.14 \pm 0.06$
    & $17.8 \pm 3.5$
    & $19.5 \pm 9.3$
    & $3.1 \pm 0.4$ \\
    \midrule
    \multirow{3}{*}{Hierarchical RL}
    & \textbf{CHiRP}
    & $89.8 \pm 3.8$
    & $1.96 \pm 0.14$
    & $8.4 \pm 3.6$
    & $2.4 \pm 2.5$
    & $20.7 \pm 0.5$ \\

    & \textbf{HIRO}
    & $65.4 \pm 10.5$
    & $0.10 \pm 0.03$
    & $24.5 \pm 10.4$
    & $17.4 \pm 16.7$
    & $6.7 \pm 0.3$ \\

    & \textbf{HAC}
    & $63.3 \pm 15.1$
    & $0.14 \pm 0.06$
    & $27.5 \pm 10.0$
    & $27.9 \pm 12.6$
    & $8.2 \pm 0.7$ \\
    \midrule
    Ours & \textbf{CDO}
    & \bnum{94.9 \pm 1.3}
    & \bnum{3.96 \pm 0.21}
    & \bnum{3.4 \pm 1.5}
    & \bnum{2.0 \pm 0.8}
    & $25.7 \pm 0.5$ \\
    \bottomrule
    \end{tabular}
    \caption{Comparison of CDO with baselines on the standard simulation setting, which matches the training distribution (mean $\pm$ std over 5 seeds). Best in bold.}
    \label{tab:comparison}
    \end{table*}

\begin{table*}[t]
    \centering
    \small
    \setlength{\tabcolsep}{2.5pt}
    \begin{tabular}{llccccc}
    \toprule
    \textbf{Cell} & \textbf{Variant}
    & \textbf{Success Rate(\%)$\uparrow$} & \textbf{Success Count$\uparrow$}
    & \textbf{Static Collision(\%)$\downarrow$} & \textbf{Dynamic Collision(\%)$\downarrow$}
    & \textbf{Energy$\downarrow$} \\
    \midrule
    \multirow{3}{*}{Standard (1 obs, no refresh)}
    & full     & \textbf{94.9 $\pm$ 1.3} & \textbf{3.96 $\pm$ 0.21} & \textbf{3.4 $\pm$ 1.5} & \textbf{2.0 $\pm$ 0.8} & 25.7 $\pm$ 0.5 \\
    & uniform  & 87.3 $\pm$ 2.6 & 3.73 $\pm$ 0.27 & 6.6 $\pm$ 2.1 & 7.8 $\pm$ 1.9 & 27.3 $\pm$ 0.5 \\
    & no\_cdo   & 82.3 $\pm$ 3.2 & 2.73 $\pm$ 0.30 & 14.4 $\pm$ 2.1 & 5.3 $\pm$ 2.7 & 21.5 $\pm$ 0.3 \\
    \midrule
    \multirow{3}{*}{Medium (3 obs, interval 50)}
    & full     & \textbf{68.3 $\pm$ 4.4} & \textbf{1.38 $\pm$ 0.21} & \textbf{26.9 $\pm$ 4.6} & \textbf{9.5 $\pm$ 3.0} & 26.6 $\pm$ 0.2 \\
    & uniform  & 52.6 $\pm$ 4.5 & 1.12 $\pm$ 0.18 & 41.5 $\pm$ 4.5 & 22.2 $\pm$ 3.9 & 30.5 $\pm$ 0.3 \\
    & no\_cdo   & 48.2 $\pm$ 2.9 & 0.72 $\pm$ 0.09 & 48.3 $\pm$ 4.9 & 14.9 $\pm$ 3.8 & 21.3 $\pm$ 0.2 \\
    \midrule
    \multirow{3}{*}{Hard (4 obs, interval 0)}
    & full     & \textbf{55.0 $\pm$ 5.6} & \textbf{0.80 $\pm$ 0.14} & \textbf{39.9 $\pm$ 5.6} & \textbf{15.6 $\pm$ 3.4} & 27.2 $\pm$ 0.2 \\
    & uniform  & 41.3 $\pm$ 7.1 & 0.56 $\pm$ 0.12 & 53.4 $\pm$ 6.7 & 26.9 $\pm$ 5.0 & 31.7 $\pm$ 0.2 \\
    & no\_cdo   & 40.4 $\pm$ 6.1 & 0.42 $\pm$ 0.05 & 57.8 $\pm$ 5.3 & 23.7 $\pm$ 1.9 & 21.1 $\pm$ 0.3 \\
    \bottomrule
    \end{tabular}
    \caption{Causal ablation of the conditioning deformation operator across three difficulty cells, with Medium and Hard out-of-distribution (mean $\pm$ std over 5 seeds). Best per cell in bold. Interval: steps before the dynamic obstacle respawns after exiting.}
    \label{tab:causal}
    \end{table*}

\textbf{Simulation Setup.}
Our simulation environment is built on a predator-prey environment \cite{li2023predator}, restricted to a two-dimensional area of $[-1,1]\times[-1,1]$ that maps to real-world scenes. We train on 70k trajectory segments (5.135M steps) drawn from expert sub-policies for the three sub-tasks, carrying no task labels, tokens, or transition annotations. Each evaluation episode lasts $400$ steps, during which the agent must continuously \emph{explore} the map, \emph{navigate} to a goal that refreshes once reached, and \emph{avoid} both static and dynamic obstacles. All results use a single fixed configuration, without per-task or per-difficulty tuning; the backbone, hyperparameters, dataset generation, and training cost are given in Appendix~\ref{app:training}.

\textbf{Real-World Setup.}
We deploy the same policy in two settings without test-time tuning. The first is a $6\,\text{m}\times 6\,\text{m}$ motion-capture arena that supplies near-ground-truth state through a NOKOV system, isolating the policy from perception noise, with a Unitree A1 quadruped and a soccer UAV executing waypoints at $20$\,Hz. The second removes that assumption in a $20\,\text{m}\times 20\,\text{m}$ GPS-denied underground garage, where a Unitree Go2 carries a Livox Mid-360 LiDAR, estimates its own state onboard through the LiDAR-inertial system Super-LIO~\cite{wang2026super}, and runs the policy on an NVIDIA Jetson Orin NX at $4$\,Hz. Neither setting layers a hand-crafted safety filter on top, so the reported collisions reflect the raw policy.

\textbf{Baseline Models and Metrics.}
We compare CDO against baselines spanning four families, offline learning, diffusion-based methods (including FDP~\cite{liu2026factorizeddiffusionpolicy} and MoDE~\cite{reuss2025mode}), online RL, and hierarchical RL. Over $5$ seeds we report success rate (SR), success count (SC), per-navigation static and dynamic collision rates (Static, Dyn), and energy. We treat SC, the number of goals reached without any collision, as the primary metric, since a cautious policy can inflate SR by reaching fewer goals. All methods share one protocol, full-episode raw rollouts without post-processing.

\subsection{Main Results}

\textbf{Comparison with Baselines.}
Table~\ref{tab:comparison} reports the Standard setting, which matches the training distribution with one static and one non-refreshing dynamic obstacle; the out-of-distribution cells are reported in the ablation studies. CDO is best on every primary metric, with the highest success rate ($94.9\%$) and success count ($3.96$) and the lowest static ($3.4\%$) and dynamic ($2.0\%$) collision rates, improving success count by $+0.35$ over the strongest baseline while using no task labels, tokens, or external controller. The strongest diffusion baseline, EDMP, pays for its test-time cost guidance with $16.0\%$ static collisions, and among the online and hierarchical RL agents only CHiRP, which switches among frozen per-task experts, exceeds SC $0.15$. Reshaping the conditioning geometry thus outperforms inferring a task and switching among policies or composing externally specified objectives, and the same-backbone ablation below attributes the gain to the learned deformation rather than backbone capacity. We treat energy as a secondary metric, as CDO's marginally higher energy reflects actively reaching more goals through goal-preserving detours rather than inefficiency.

\begin{figure*}[t]
\centering
\includegraphics[width=\linewidth]{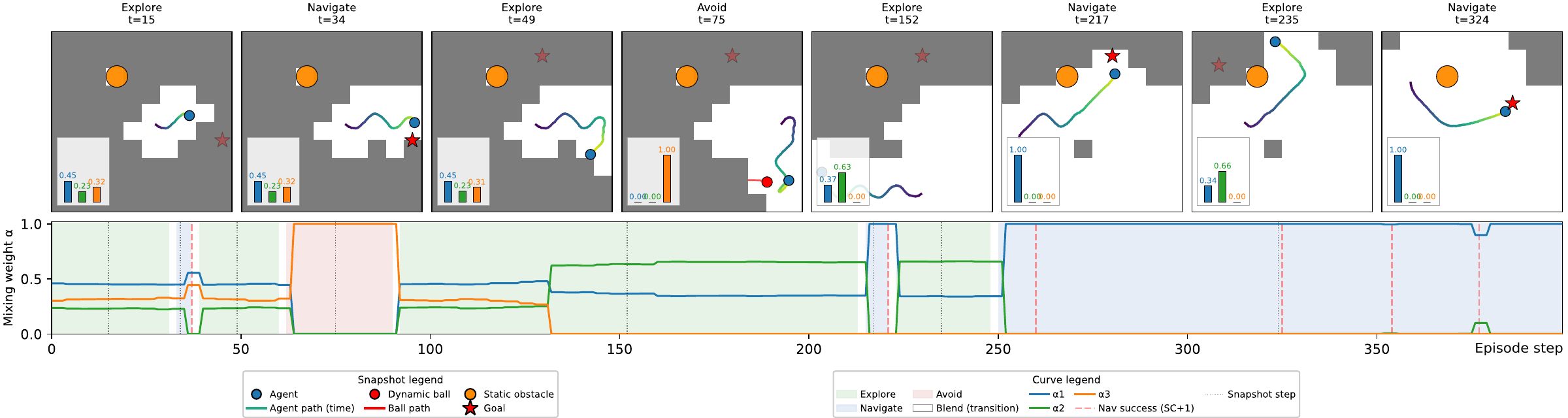}
\caption{Emergent commit-within / blend-across behavior in one $400$-step deployment episode. Top, eight top-down snapshots with the instantaneous mixing weights $\boldsymbol{\alpha}$ inset; bottom, the full-episode $\boldsymbol{\alpha}(t)$ against the ground-truth task phase.}
\label{fig:cdo-rollout}
\end{figure*}

\textbf{Emergent Commit-and-Blend Behavior.}
Figure~\ref{fig:cdo-rollout} traces the operator through one $400$-step, collision-free episode. Although CDO never sees a task label, token, or transition, the learned mixing weights align with the ground-truth task phase, one basis dominating navigation and another avoidance, with exploration expressed as a blend. Consistent with the selective objective, $\boldsymbol{\alpha}$ collapses to a near one-hot code \emph{within} committed segments (navigation $\alpha\!\approx\!0.83$, avoidance $\alpha\!\approx\!0.88$) and spreads in the bands \emph{between} tasks, so the model learns when and how to transition without transition annotations. This alignment is emergent and seed-specific, and since the bases are identifiable only up to re-mixing we claim no canonical per-seed assignment.

\textbf{Structured Cross-Task Continuity.}
We next test the central claim that CDO models cross-task \emph{entanglement} instead of switching one task at a time. During avoidance we measure a towards-direction ratio, the fraction of the $T$ avoidance steps whose executed velocity $\mathbf{v}_t$ is aligned with a reference direction $\mathbf{r}_t$,
\begin{equation}
\text{TR} = \frac{1}{T} \sum_{t=1}^{T} \mathbb{I}\!\left( \frac{\mathbf{v}_t \cdot \mathbf{r}_t}{\|\mathbf{v}_t\| \|\mathbf{r}_t\|} > 0 \right),
\label{eq:tr}
\end{equation}
where setting $\mathbf{r}_t$ to the vector toward the discovered goal yields TR-G, and toward the nearest unexplored frontier yields TR-E (measured before the goal is discovered); steps with zero $\mathbf{v}_t$ or $\mathbf{r}_t$ are excluded. The full operator stays aligned far more often than either control on both axes (TR-E $0.95$ vs.\ $0.67/0.74$, TR-G $0.76$ vs.\ $0.57/0.59$). Without the learned deformation, avoidance collapses into an escape that ignores the goal and frontier, whereas CDO biases evasive maneuvers back toward them. This indicates that the cross-task coupling is produced by the operator, not the shared backbone.

\begin{figure}[t]
    \centering
    \includegraphics[width=\linewidth]{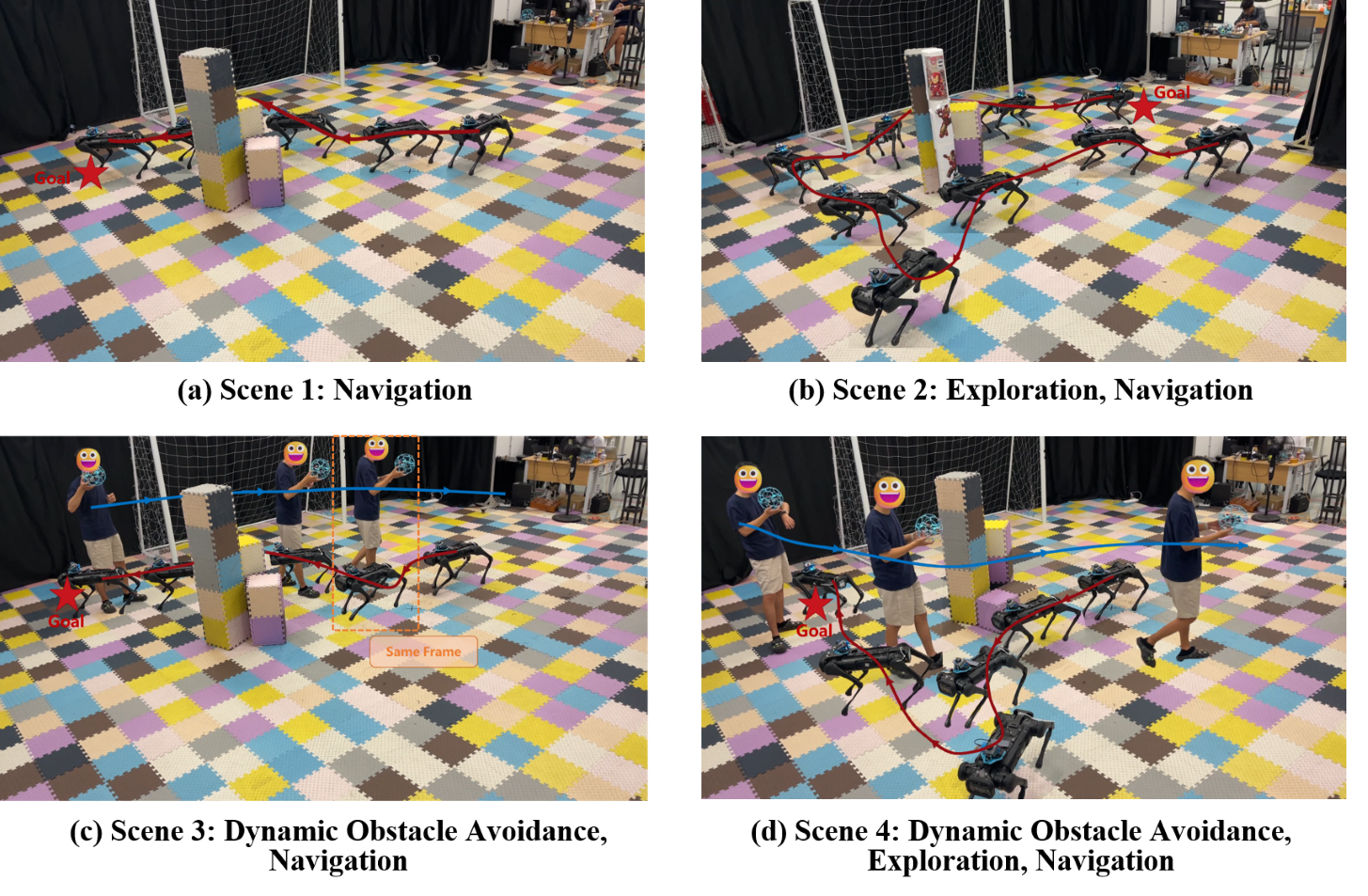}\\[3pt]
    \includegraphics[width=\linewidth]{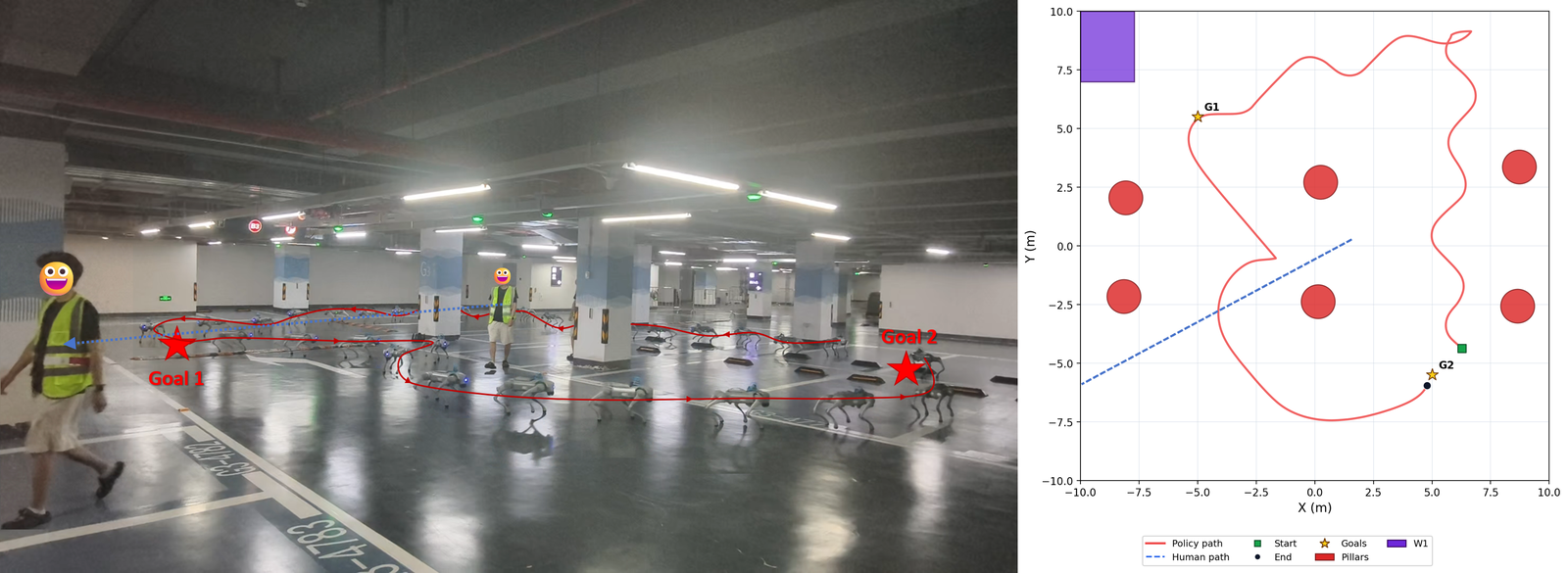}
    \caption{Real-world deployment of CDO.}
    \label{fig:realworld}
\end{figure}

\textbf{Real-World Deployment.}
\label{sec:realworld}
CDO transfers to both settings with no test-time tuning. In the motion-capture arena we test four scene types of increasing composition, each $10$ times with random initialization (Fig.~\ref{fig:realworld} and Table~\ref{tab:real_world_exp}); the only two collisions occur when a goal refreshes next to an obstacle. In the underground garage (Fig.~\ref{fig:realworld}, bottom) the same policy stays effective when its conditioning is driven by onboard LiDAR-inertial state estimation over a workspace more than ten times larger, reaching successive goals while weaving between pillars, which indicates that the learned modulation survives realistic perception noise. Acting only on the conditioning signal, CDO adds little overhead, running at $36.6$\,Hz on an RTX 4090 and sustaining the $4$\,Hz onboard rate on the Jetson Orin NX.

\begin{table}[t]
\centering
\small
\setlength{\tabcolsep}{5pt}
\begin{tabular}{lcccc}
\toprule
\textbf{Trials} & \textbf{Scene 1} & \textbf{Scene 2}  & \textbf{Scene 3}   & \textbf{Scene 4}\\
\midrule
Success / Total    & 10 / 10 & 10 / 10 & 9 / 10 & 9 / 10 \\
Static Collision  & 0 & 0 & 0 & 1 \\
Dynamic Collision & 0 & 0 & 1 & 0 \\
Navigation Failed & 0 & 0 & 0 & 0 \\
\bottomrule
\end{tabular}
\caption{Real-world experiment results of CDO in 4 scenes.}
\label{tab:real_world_exp}
\end{table}

\subsection{Ablation Studies}

\textbf{Does the Learned Deformation Matter?}
\label{sec:causal}
To test whether the deformation causally drives behavior, we compare against two controls that share the identical backbone and change only the deformation, \texttt{no\_cdo} (disabled) and \texttt{uniform} (a fixed uniform $\boldsymbol{\alpha}$); if the deformation had no effect, both would match the full model. We evaluate the training-distribution Standard cell and two harder cells (Medium, Hard) whose obstacle density and respawn frequency exceed anything seen in training, so they probe out-of-distribution behavior. Across all three cells the full operator attains the best SR and SC (Table~\ref{tab:causal}), raising success count over the clean same-backbone control \texttt{no\_cdo} by $+1.23$, $+0.66$, and $+0.38$ (pooled $\Delta\text{SC}\!\approx\!+0.76$) and success rate by up to $+20.1$ points at consistently lower collision rates; against \texttt{uniform} the pooled gain is $\Delta\text{SC}=+0.25$, evidence that the learned deformation, not incidental backbone capacity, produces the gains. Energy is unbolded, since the lower energy of \texttt{no\_cdo} reflects fewer goals reached rather than better trajectories. Independently trained controls (a plain MLP conditioner, FiLM, hard basis selection, and ungated soft mixing) and token-conditioned diffusion policies are reported in Appendix~\ref{app:extra}.

\textbf{Ablating the Selective Modulation.}
We further ablate the selectivity terms of Eq.~\eqref{eq:cdo-reg} by dropping the entropy floor, the commitment term, or both, or by ungating them with a dataset-mean constant. Every control loses success count (SC $3.46$--$3.72$ vs.\ $3.96$) and raises static collisions relative to the full model, and ungating the terms is no better than dropping them entirely (both SC $3.46$), showing that the state-dependent gating, not the added regularizers, drives the gain.

\textbf{Out-of-Distribution Robustness.}
We finally stress the policy along denser static obstacles, more frequent dynamic respawns, and a combined difficulty ladder, comparing at every operating point against the same two controls. CDO degrades gracefully and stays above both controls in success rate and success count on every axis, improving success rate by $+18.4$ points over \texttt{no\_cdo} and $+14.1$ over \texttt{uniform} averaged over the ten cells, with a larger margin in every shifted cell than in the Standard cell (e.g., $87.4\%$ success under immediate dynamic respawn against $73.0\%$ and $67.2\%$).

\section{Conclusion}
\label{sec:conclusion}

We presented CDO, which recasts multi-task trajectory generation as the continuous reshaping of a shared conditioning geometry rather than inferring a task and switching among task-specific policies. Trained only on disjoint single-task fragments, a single shared decoder produces adaptive multi-task behavior while an ambiguity-gated modulation keeps the deformation selective, and CDO transfers zero-shot to real robots in real time. Three limitations remain: our evidence is limited to the three evaluated behaviors and settings, the number of deformation bases $K$ is preset, and CDO reshapes conditioning rather than low-level control, so it offers no formal safety guarantee and deployment still depends on the downstream tracking controller.

\bibliography{references}

\appendix
\setcounter{secnumdepth}{2}
\setcounter{figure}{0}
\setcounter{table}{0}
\renewcommand{\thefigure}{S\arabic{figure}}
\renewcommand{\thetable}{S\arabic{table}}
\section*{Technical Appendix}

This appendix collects material that supports the main text. Appendix~\ref{app:training} gives the training details, Appendix~\ref{app:eval} the evaluation details, and Appendix~\ref{app:additional} additional experimental details. Appendix~\ref{app:extra} reports additional controls and diagnostics: joint-objective metrics, independently trained conditioning controls, token-conditioned policies, and a task-phase probe; the training overhead is reported in Appendix~\ref{app:cost}.

\section{Further Training Details of CDO}
\label{app:training}

\subsection{Simulation Environment and Task Composition}
\label{app:env}
\begin{figure}[t]
    \centering
    \includegraphics[width=\linewidth]{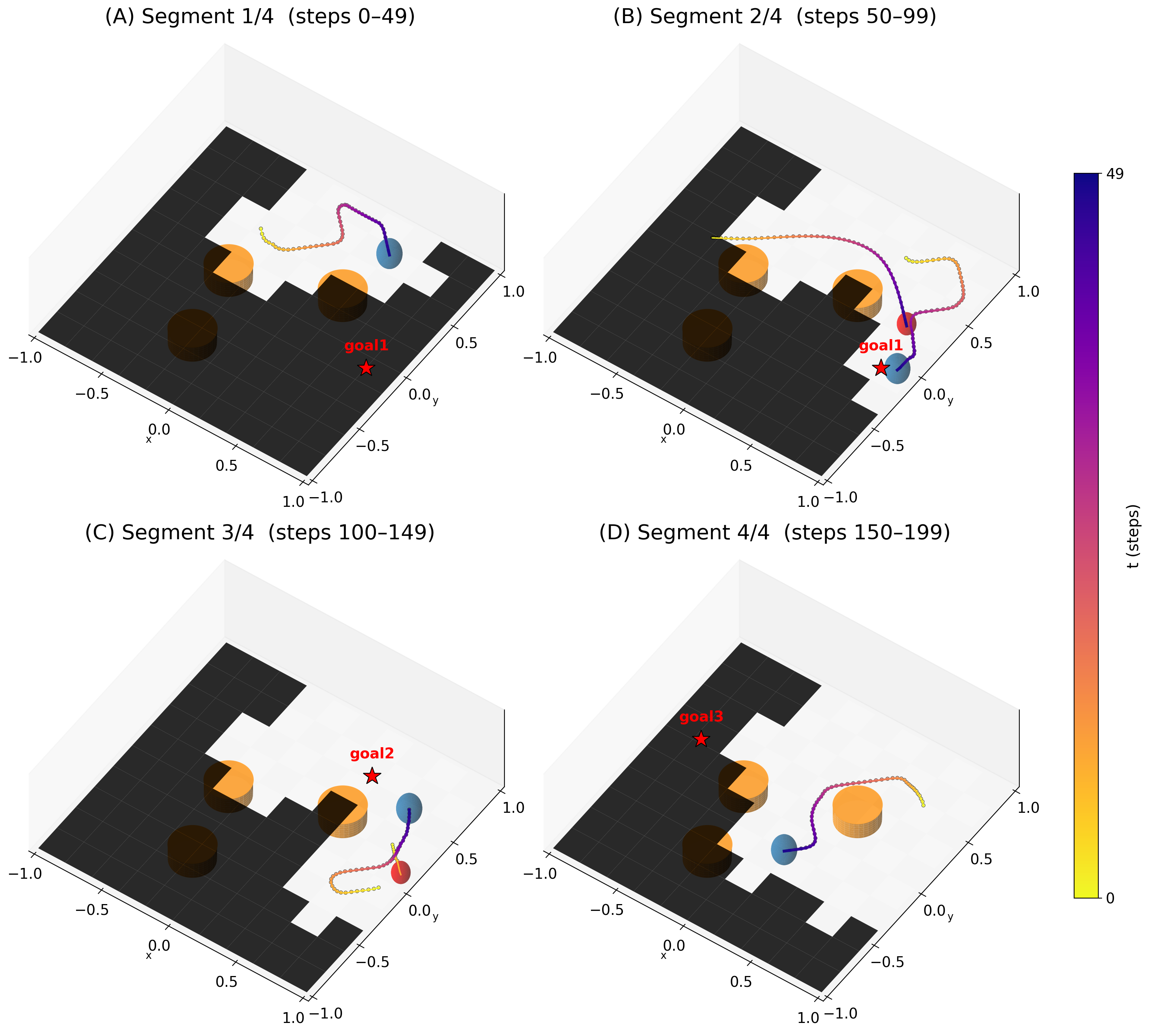}
    \caption{Illustration of sub-tasks and their composition into a complex task. The blue sphere denotes the agent, the red sphere the dynamic obstacle, the three orange cylinders the static obstacles, and the red pentagram the goal. In the exploration map, black regions are unexplored and white regions explored. Trajectory points are colored by time step, with the gradient shown on the right.}
    \label{fig:three-tasks-supp}
\end{figure}

Our simulation environment is built on a predator-prey environment \cite{li2023predator}, restricted to a two-dimensional area of $[-1,1]\times[-1,1]$ that maps to real-world scenes. We instantiate three sub-tasks, exploration, navigation, and dynamic obstacle avoidance, with static obstacle avoidance present in all three, and the agent perceives only its local region. Figure~\ref{fig:three-tasks-supp} illustrates how the three sub-tasks are temporally stitched into a single long-horizon complex task. For the example shown, the composition is (A) exploration in partially observed maps searching for goal 1, (B) navigation to the discovered goal 1 while avoiding a dynamic obstacle speeding toward the agent, (C) navigation to the randomly refreshed goal 2 as it appears in the explored area, and (D) continued exploration until goal 3 is found. This sequence highlights how heterogeneous behaviors are combined to fulfill one complex task while the agent perceives only its local region.

\subsection{Dataset Generation}
\label{app:data}
All data segments are produced by expert sub-policies. For each sub-task we compare optimization-based and RL-based generators and keep the stronger one. Exploration trajectories are collected with an open-source coverage path planning library \cite{area-coverage-path-planning} that uses a Tangent Bug and flood-fill strategy to explore unknown areas efficiently, whereas navigation and dynamic obstacle avoidance trajectories are generated by task-specific DDPG agents. We unify the heterogeneous per-task data into a single structural format and randomly sample 70k trajectory segments, totaling 5.135M time steps at a $0.1$\,s interval per step. Because navigation segments are typically much shorter than exploration and avoidance ones, the corpus contains roughly $50$k navigation, $10$k exploration, and $10$k avoidance segments, which keeps the per-task step counts far closer to balance than the segment counts alone suggest. We apply no task-balanced sampler and no inverse-frequency reweighting, so the residual $5{:}1{:}1$ imbalance in segment counts also tests whether the operator still learns a high-quality multi-task policy from an unevenly composed corpus. The data carry no task labels, tokens, or transition annotations.
The condition $\boldsymbol{c}$ is a $120$-dimensional vector. Its first $20$ dimensions hold low-dimensional geometry: the agent position, velocity, and radius; the nearest static obstacle as relative position, relative velocity, center distance, and radius; the dynamic obstacle in the same layout; and the goal position with the agent-to-goal distance. The remaining $100$ dimensions hold a flattened $10\times10$ local occupancy map. Fields of unobserved entities are zero-masked, and no task token is stored in the condition. The prediction target is the low-dimensional planar waypoint sequence executed by the agent, where each action is the next-step absolute position. In the planar setting evaluated here the height and orientation channels of the trajectory are constant, so the model predicts planar waypoints. Observations and actions are normalized per channel to $[-1,1]$ using dataset-wide minimum and maximum statistics, with constant channels mapped to zero.

The navigation and dynamic obstacle avoidance experts are DDPG agents trained separately in single-task environments, each a three-hidden-layer MLP of width $64$ with actor and critic learning rates $10^{-4}$ and $10^{-3}$, batch size $256$, a replay buffer of $5\times10^{5}$, discount $\gamma=0.95$, and soft-update rate $\tau=0.01$. The exploration expert is the rule-based coverage planner above.

\subsection{Diffusion Backbone and Noising Schedule}
\label{app:backbone}
The shared trajectory decoder is a transformer DDPM with $6$ layers, $8$ attention heads, a latent width of $256$, and $1024$-dimensional feed-forward blocks, using $10$ denoising steps (the diffusion horizon $K$) for both training and inference. We use a DDPM scheduler with a cosine noise schedule, a fixed small posterior variance, and $\epsilon$ prediction.

\textbf{Forward noising process.} Let $\boldsymbol{\tau}^0$ be a clean trajectory and $\boldsymbol{c}$ its conditioning signal. The forward process gradually corrupts $\boldsymbol{\tau}^0$ over $K$ steps by adding Gaussian noise under a variance schedule $\{\beta_k\}_{k=1}^{K}$,
\begin{equation}
q(\boldsymbol{\tau}^k \mid \boldsymbol{\tau}^{k-1}) = \mathcal{N}\!\big(\boldsymbol{\tau}^k;\, \sqrt{1-\beta_k}\,\boldsymbol{\tau}^{k-1},\, \beta_k \mathbf{I}\big).
\end{equation}
Writing $\alpha_k = 1-\beta_k$ and $\bar\alpha_k = \prod_{i=1}^{k}\alpha_i$, the marginal at any step admits the closed form
\begin{equation} \label{eq:app-forward}
\boldsymbol{\tau}^k = \sqrt{\bar\alpha_k}\,\boldsymbol{\tau}^0 + \sqrt{1-\bar\alpha_k}\,\boldsymbol{\epsilon}, \qquad \boldsymbol{\epsilon}\sim\mathcal{N}(\mathbf{0},\mathbf{I}),
\end{equation}
which is the noised trajectory used in Eq.~\eqref{eq2}. The cosine schedule sets the cumulative product through a squared cosine of the normalized step,
\begin{equation}
\bar\alpha_k = \frac{h(k)}{h(0)}, \qquad h(k) = \cos^2\!\Big( \frac{k/K + s}{1+s}\cdot \frac{\pi}{2} \Big),
\end{equation}
with a small offset $s$, and recovers the per-step $\beta_k = 1 - \bar\alpha_k/\bar\alpha_{k-1}$ clipped to a maximum for numerical stability. Relative to a linear schedule, the cosine variant injects noise more gradually near $k=0$ and thus better preserves fine trajectory structure at low noise levels.

\textbf{Reverse denoising process.} Generation reverses this chain. Starting from $\boldsymbol{\tau}^K\sim\mathcal{N}(\mathbf{0},\mathbf{I})$, each step draws
\begin{equation}
p_\theta(\boldsymbol{\tau}^{k-1}\mid \boldsymbol{\tau}^k,\boldsymbol{c}) = \mathcal{N}\!\big(\boldsymbol{\tau}^{k-1};\, \boldsymbol{\mu}_\theta(\boldsymbol{\tau}^k,\boldsymbol{c},k),\, \sigma_k^2 \mathbf{I}\big).
\end{equation}
Under $\epsilon$ prediction the network $\boldsymbol{\epsilon}_\theta$ estimates the noise contained in $\boldsymbol{\tau}^k$, and the posterior mean is
\begin{equation} \label{eq:app-reverse}
\boldsymbol{\mu}_\theta(\boldsymbol{\tau}^k,\boldsymbol{c},k) = \frac{1}{\sqrt{\alpha_k}}\Big( \boldsymbol{\tau}^k - \frac{\beta_k}{\sqrt{1-\bar\alpha_k}}\,\boldsymbol{\epsilon}_\theta(\boldsymbol{\tau}^k,\boldsymbol{c},k) \Big),
\end{equation}
so one sampling step is $\boldsymbol{\tau}^{k-1} = \boldsymbol{\mu}_\theta(\boldsymbol{\tau}^k,\boldsymbol{c},k) + \sigma_k \boldsymbol{z}$, with $\boldsymbol{z}\sim\mathcal{N}(\mathbf{0},\mathbf{I})$ for $k>1$ and $\boldsymbol{z}=\mathbf{0}$ at the final step. The sampling variance is taken from the forward posterior, $\sigma_k^2 = \tilde\beta_k = \frac{1-\bar\alpha_{k-1}}{1-\bar\alpha_k}\,\beta_k$. Iterating from $\boldsymbol{\tau}^K$ down to $\boldsymbol{\tau}^0$ yields one clean trajectory, and since CDO acts only on $\boldsymbol{c}$ the reverse recursion is unchanged apart from the deformed conditioning it consumes.

\textbf{Training objective.} We do not learn the variance and train only $\boldsymbol{\epsilon}_\theta$ with the simplified denoising loss. Drawing a step $k$ uniformly and a noise vector $\boldsymbol{\epsilon}$, forming $\boldsymbol{\tau}^k$ by Eq.~\eqref{eq:app-forward}, we minimize a masked mean-squared error between the true and predicted noise,
\begin{equation} \label{eq:app-diff}
\mathcal{L}_{\text{reco}} = \mathbb{E}_{k,\boldsymbol{\tau}^0,\boldsymbol{\epsilon}}\Big[ \big\| \boldsymbol{m}\odot\big( \boldsymbol{\epsilon} - \boldsymbol{\epsilon}_\theta(\boldsymbol{\tau}^k,\boldsymbol{c},k) \big) \big\|_2^2 \Big],
\end{equation}
where $\boldsymbol{m}$ masks padded or invalid waypoints over the horizon and $\odot$ is the elementwise product. This is Eq.~\eqref{eq2} with the waypoint mask made explicit, and it is the $\mathcal{L}_{\text{reco}}$ term of the objective in Eq.~\eqref{eq:objective}. Because the target is the noise injected into demonstrated trajectories, training reduces to behavior cloning through diffusion, letting the shared decoder learn multi-task behavior end to end from unlabeled fragments while CDO and the selectivity terms shape how the conditioning is deformed on top of this backbone.

The conditioning is embedded into $256$-D tokens by lightweight encoders. Matching the pipeline in Fig.~\ref{fig:Pipeline}, the low-dimensional geometry that summarizes the agent state and the goal and the flattened $10\times10$ local occupancy map are embedded into $256$-D condition tokens, and the noisy $2$-D action is likewise projected to $256$ dimensions. The resulting condition sequence is $[\text{diffusion-time},\ \text{geometry},\ \text{map}]$, and CDO deforms the geometry and map tokens that carry the state, goal, and map information (Fig.~\ref{fig:Pipeline} draws the state and goal encoders separately for clarity). The decoder applies a lower-triangular causal self-attention mask over the target waypoints and cross-attends to this condition memory, with separate learned absolute positional embeddings for the action and condition streams. The model uses horizon $H\!=\!12$ and, at deployment, replans every $k\!=\!4$ steps.

\subsection{Operator Hyperparameters}
\label{app:operator}
The operator uses $K\!=\!3$ deformation bases with a FiLM-style deformation and a fixed residual scale of $0.4$. The ambiguity signal follows Eq.~\eqref{eq:ambiguity} with $S\!=\!4$ perturbations of standard deviation $\sigma\!=\!0.05$ and scale $\omega\!=\!0.06$; it re-evaluates only the mixing weights and runs no extra decoder sampling. No hard gate is applied at inference; selectivity comes from the training-time regularizer alone. The bounded-deformation penalty also includes a soft cap: the part of $\|\Delta\boldsymbol{c}_t\|_2$ above $4.0$ is penalized quadratically with weight $10^{-2}$, and no hard clipping is applied. The CDO regularizer (Eq.~\eqref{eq:cdo-reg}) is scaled by an outer weight of $10^{-2}$, and each term additionally carries an inner weight. Table~\ref{tab:cdo-hparams} lists the operator and regularizer settings; all results use this single configuration without per-task or per-difficulty tuning.

\begin{table}[t]
\centering
\small
\begin{tabular}{lc}
\toprule
\textbf{Component} & \textbf{Value} \\
\midrule
Deformation bases $K$        & $3$ \\
Residual scale               & $0.4$ \\
Soft norm cap / weight & $4.0$ / $10^{-2}$ \\
Outer CDO loss weight        & $10^{-2}$ \\
Deformation weight           & $1.0$ \\
Diversity weight             & $2\times10^{-2}$ \\
Entropy-floor target         & $0.65$ \\
Entropy-floor weight         & $8.0$ (eff. $\approx8\times10^{-2}$) \\
Commitment weight            & $4\times10^{-2}$ (eff. $\approx4\times10^{-4}$) \\
Commitment target            & $0.9$ \\
Ambiguity perturbations $S$  & $4$ \\
Perturbation std $\sigma$    & $0.05$ \\
Ambiguity scale $\omega$     & $0.06$ \\
\bottomrule
\end{tabular}
\caption{Operator and regularizer settings of the main model. The entropy-floor and commitment terms are additionally scaled by the outer CDO loss weight; their approximate effective weights are shown in parentheses.}
\label{tab:cdo-hparams}
\end{table}

\subsection{Training Procedure and Compute}
\label{app:compute}
We train the main CDO stage on a single NVIDIA RTX 4090 GPU with the AdamW optimizer at a learning rate of $10^{-4}$, betas $(0.9,0.95)$, and weight decay $10^{-3}$, using a batch size of $2048$, a $2{,}000$-step linear warmup followed by a cosine schedule, and $40{,}000$ optimizer steps. An exponential moving average of the weights is maintained every step, with inverse gamma $1.0$, power $0.75$, and maximum decay $0.9999$. Training runs in $32$-bit precision without gradient clipping. At deployment the trajectory model replans every $k\!=\!4$ steps. We use PyTorch $2.4$ on Ubuntu $20.04$. The warm-start stage and the CDO stage each take about $1.1$ hours for their $40{,}000$ steps on one RTX 4090; earlier backbone decoder pre-training stages take about $12$ hours on the same RTX 4090.

\subsection{Training Cost}
\label{app:cost}
Estimating the ambiguity signal adds $S\!=\!4$ evaluations of the aggregator and mixing head on perturbed conditioning per training step, with no decoder sampling. We time training updates on one RTX 4090 in FP32 at batch size $2048$, averaging $200$ timed updates after $50$ warm-up updates over three repeats and excluding data loading, EMA, and checkpointing. An update takes $78.24$\,ms for the plain backbone, $81.12$\,ms with the operator but without the perturbations, and $81.25$\,ms for full CDO, a $3.8\%$ increase in total, of which the perturbations account for $0.16\%$. Peak GPU memory rises from $3{,}916$ to $4{,}066$\,MiB and is unchanged by the perturbations. The four perturbation evaluations run only during training; at deployment, $\boldsymbol{\alpha}$ is produced in a single forward pass with no ambiguity estimation.

\section{Further Evaluation Details of CDO}
\label{app:eval}

\subsection{Evaluation Protocol and Metrics}
\label{app:metrics}
Each evaluation episode lasts $400$ steps, during which the agent must continuously explore the map, navigate to a goal that refreshes during the episode once reached, and avoid both static and dynamic obstacles. For every episode we record the total number of goals reached (\textit{Reach Count}) and, among them, the number of goals reached without any collision (\textit{Success Count}, SC). The reach count enters only through the definition of the success rate below and is not reported as a metric of its own. We report (1) the rate of successful, collision-free navigation (\textit{Success Rate} $=$ \textit{Success Count}$/$\textit{Reach Count}, SR), (2) the average number of successful navigations per episode (SC), (3) the collision rate with static obstacles per navigation (Static), (4) the collision rate with the dynamic obstacle per navigation (Dyn), and (5) the average energy consumption per episode (Energy), defined as the integral of the squared acceleration over time, $E = \int_{0}^{T} \|\ddot{\boldsymbol{\tau}}(t)\|^{2}\, dt$, with units of $m^2/s^3$.

We treat SC as the primary metric, since it counts collision-free goal completions per episode, while SR is a conservatism-aware measure that a cautious policy reaching fewer goals can still inflate, and energy is a secondary metric that reflects how much the policy moves rather than trajectory quality. All methods are evaluated under a single unified protocol, namely full-episode $400$-step rollouts with the raw policy and no post-processing, where trajectory models replan every $k\!=\!4$ steps and model-free agents act per step.

\subsection{Seeds and Aggregation}
\label{app:stats}
Unless otherwise noted, each simulation result aggregates $5$ seeds with $50$ episodes per seed. Within each seed, SC and energy are averaged over the $50$ episodes, while SR and the collision rates are computed from counts pooled over those episodes; we report the mean and standard deviation across seeds.

\subsection{Real-World Deployment Details}
\label{app:realworld}

\begin{figure*}[t]
  \centering
  \includegraphics[width=0.32\textwidth]{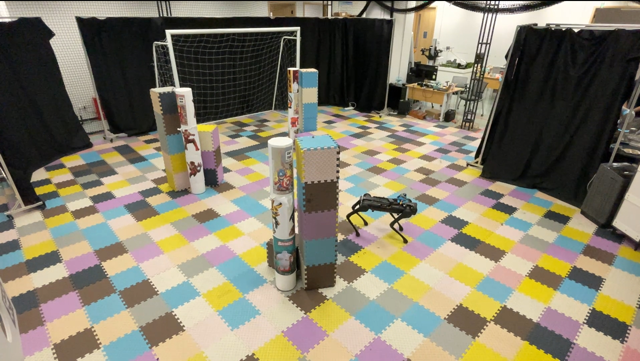}
  \hfill
  \includegraphics[width=0.32\textwidth]{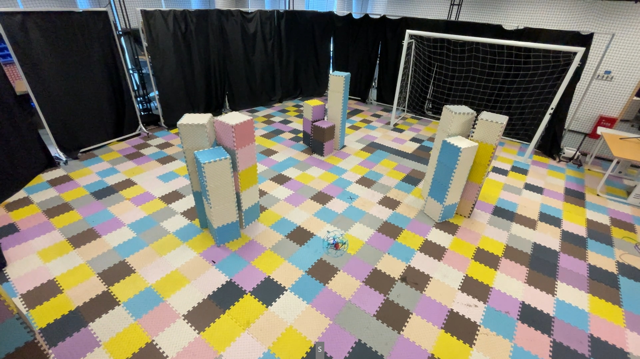}
  \hfill
  \includegraphics[width=0.32\textwidth]{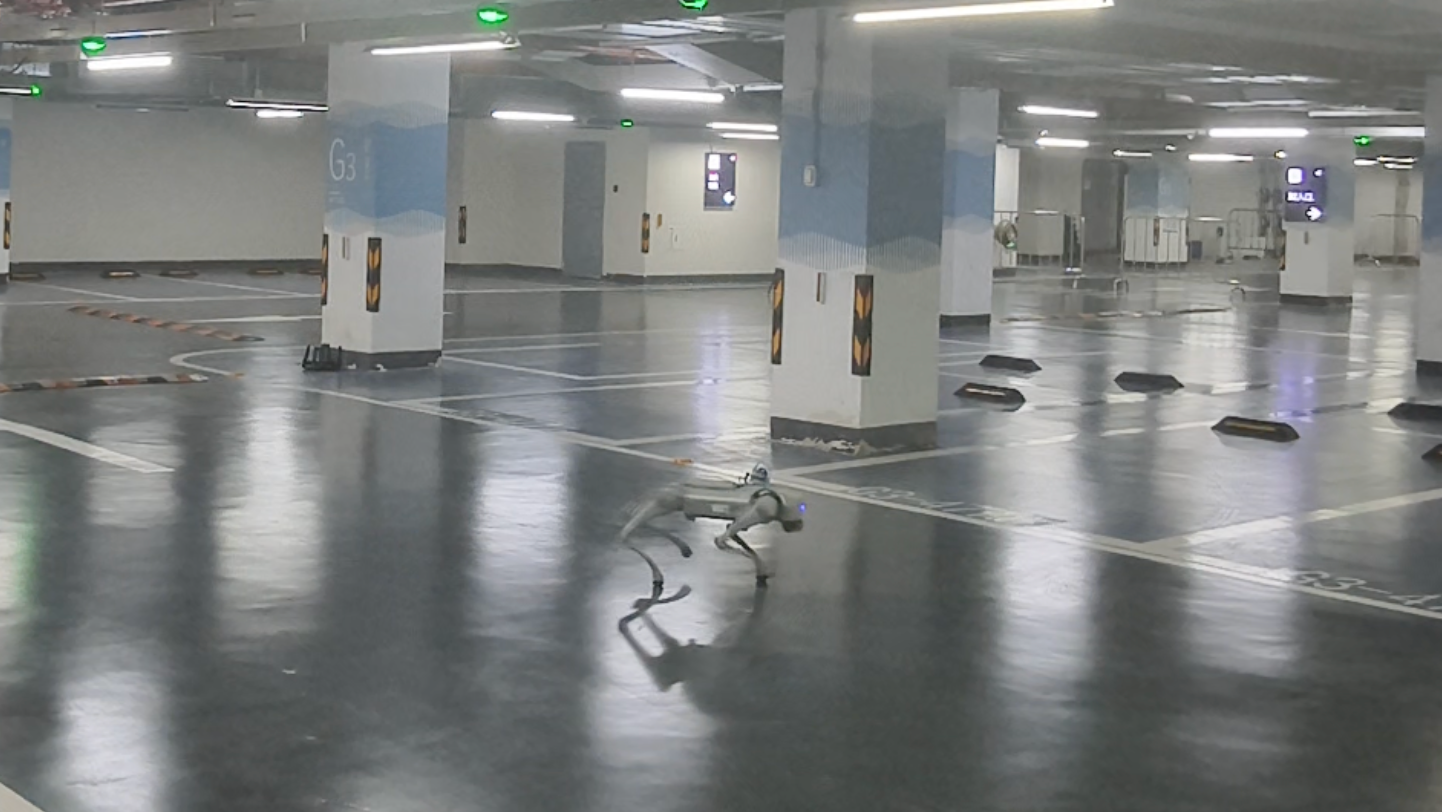}
  \caption{Real-robot platforms executing CDO trajectories. (a) Unitree A1 quadruped and (b) soccer UAV in the $6\,\text{m}\times 6\,\text{m}$ motion-capture arena, and (c) Unitree Go2 quadruped in the $20\,\text{m}\times 20\,\text{m}$ underground garage. Each interleaves exploration, navigation, and dynamic obstacle avoidance.}
  \label{fig:realworld-platforms}
\end{figure*}

This section expands the scene setup summarized in the main text. We deploy the same policy in two settings without test-time tuning, and no hand-crafted safety filter or collision-avoidance controller is applied on top of the policy in either, so the reported collisions reflect the raw generated trajectories.

\textbf{Motion-capture arena.} We set up a $6\,\text{m}\times 6\,\text{m}$ site with multiple cylinders and rectangular prisms as static obstacles and a human as the dynamic obstacle. To isolate the contribution of the trajectory-generation policy, the robot state and obstacle positions are obtained from the NOKOV motion-capture system, which provides low-noise, near-ground-truth observations. The robot perception range is a circle of radius $0.6$\,m centered at the robot, matching the partial observability used in simulation. Trajectory deployment is performed on a Unitree A1 quadruped and a soccer UAV. CDO is executed on a workstation with an NVIDIA RTX 4090 GPU at a $20$\,Hz control frequency, where each inference predicts $12$ waypoints, the first $4$ of which are executed, and the generated commands are transmitted to the onboard computer for execution.

\textbf{Onboard-LiDAR garage.} A Unitree Go2 quadruped is tested in a $20\,\text{m}\times 20\,\text{m}$ underground garage, a substantially larger and GPS-denied environment. The robot carries a Livox Mid-360 LiDAR and estimates its own pose onboard through the LiDAR-inertial odometry system Super-LIO~\cite{wang2026super}, rather than receiving it from motion capture, and the local occupancy used as the map conditioning is built incrementally from the same LiDAR stream. The robot perception range is a circle of radius $2$\,m centered at the robot. The policy is executed entirely onboard on an NVIDIA Jetson Orin NX and publishes a trajectory at $4$\,Hz, and the resulting waypoints are executed by a trajectory-tracking controller built on the Unitree SDK. This deployment closes the perception gap of the motion-capture arena, since the conditioning signal that CDO deforms is produced by real onboard sensing.

Figure~\ref{fig:realworld-platforms} shows the real-robot platforms executing CDO trajectories, where the same policy drives a Unitree A1 quadruped and a soccer UAV in the motion-capture arena and a Unitree Go2 quadruped in the underground garage, without any per-platform tuning. Across all platforms the generated trajectories interleave exploration, navigation, and obstacle avoidance while keeping the robot clear of the static and dynamic obstacles.

\subsection{Inference Latency}
\label{app:latency}
Because CDO acts only on the conditioning signal, it adds little cost at deployment. Table~\ref{tab:latency-supp} reports end-to-end per-inference latency on a single RTX 4090. The bare diffusion decoder (10 denoising steps) runs at $37.2$\,Hz, and enabling the CDO deformation changes this by only $0.46$\,ms ($1.7\%$), leaving the full policy at $27.31$\,ms and $36.6$\,Hz. This margin is comfortable for both deployment settings, the $20$\,Hz workstation-driven loop of the motion-capture arena and the $4$\,Hz replanning rate used in the underground garage, where the policy runs on an onboard Jetson Orin NX and shares compute with LiDAR odometry and occupancy mapping.

\begin{table}[t]
\centering
\resizebox{\columnwidth}{!}{%
\begin{tabular}{lcc}
\toprule
\textbf{Component / Variant} & \textbf{Latency (ms) $\downarrow$} & \textbf{Rate (Hz) $\uparrow$} \\
\midrule
Raw policy, diffusion decoder & $26.85 \pm 0.40$ & $37.2$ \\
CDO (decoder + deformation) & $27.31 \pm 0.38$ & $36.6$ \\
\bottomrule
\end{tabular}%
}
\caption{Per-inference latency on a single RTX 4090 with 10 denoising steps, averaged over 300 calls after 30 warm-up calls.}
\label{tab:latency-supp}
\end{table}

\begin{table*}[t]
\centering
\footnotesize
\resizebox{\textwidth}{!}{%
\begin{tabular}{p{0.10\textwidth}p{0.31\textwidth}p{0.29\textwidth}p{0.24\textwidth}}
\toprule
\textbf{Method} & \textbf{Architecture} & \textbf{Training} & \textbf{Adaptation to our task} \\
\midrule
MTDT & causal Decision Transformer, context 20, dim 128, 3 layers, 1 head, dropout 0.1 & AdamW, lr $10^{-4}$, wd $10^{-4}$, batch 16, 10k warm-up & 13-D state, 2-D action; ground-truth task index; rule-based exploration \\
PromptDT & prompt-conditioned Decision Transformer, context 20, prompt of 5 steps, dim 128, 3 layers, 1 head & AdamW, lr $10^{-4}$, wd $10^{-4}$, batch 16, 10k warm-up & 13-D state, 2-D action; ground-truth task index; rule-based exploration \\
MTCQL & tanh-Gaussian actor $3{\times}256$, twin Q $3{\times}256$ & 1M steps, batch 512, $\gamma{=}0.99$, $\tau{=}0.005$, CQL $\alpha{=}5$ & two actors selected by task index; rule-based exploration \\
MTIQL & Gaussian actor $2{\times}256$, twin Q and V $2{\times}256$ & 1M steps, batch 512, $\gamma{=}0.99$, expectile 0.7, $\beta{=}3$, lr $3{\times}10^{-4}$ & two actors selected by task index; rule-based exploration \\
NoMaD & 4-layer, 4-head Transformer encoder (dim 256) with a conditional U-Net, 10 diffusion steps & 100 epochs, AdamW, lr $2{\times}10^{-4}$, cosine schedule & 120-D observation plus a scalar task identifier, horizon 4 \\
DTG & CRNN trajectory denoiser & 80k steps, batch 2048, lr $10^{-4}$ & 120-D observation, horizon 12, no task ID \\
MoDE & 6-layer Transformer with four hard-routed experts & 80k steps, batch 2048, load-balance weight 0.01 & 120-D observation, no task ID \\
MPD & Conv1D--FiLM trajectory prior & 80k steps, batch 2048, guided sampling & costs from observable quantities only \\
EDMP & MPD prior with a six-margin candidate ensemble & reuses the MPD model & candidate selection from observable quantities \\
FDP & three Transformer components with continuous score mixing & 80k steps, batch 4096, dropout 0.2 & 120-D observation, horizon 12, no task ID \\
DDPG & MLP actor $256{\times}2$ & off-policy, per-step action & 120-D observation \\
SAC & Gaussian actor with twin Q & 400k steps, batch 256, lr $3{\times}10^{-4}$ & 120-D observation, per-step action \\
Soft-Mod. & two layers of four soft-routed modules & 400k steps, batch 256, $\gamma{=}0.99$ & 120-D observation, no task ID \\
CHiRP & three-option Double DQN over fixed low-level experts & 40k episodes, lr $10^{-3}$ & privileged 18-D high-level state \\
HIRO & manager/worker TD3 & 400k steps, subgoal period 10 & manager: 120-D observation; worker: observation plus subgoal \\
HAC & two-level SAC with hindsight & 400k steps, subgoal period 10 & high level: 120-D observation; low level: observation plus subgoal \\
\bottomrule
\end{tabular}
}
\caption{Architecture, training settings, and task adaptation of the baselines.}
\label{tab:baseline-hparams}
\end{table*}%

\section{Additional Experimental Details}
\label{app:additional}

\subsection{Baseline Models}
\label{app:baselines}
We compare CDO against baselines spanning four families. The baselines differ in how much task information they receive, and several run under settings more favorable than CDO, which uses no task identity. The offline value-based agents use two task-specific actors selected at test time by the ground-truth task index, the offline sequence model conditions on a lower-dimensional privileged state, and all offline learners are additionally given our rule-based exploration module they otherwise fail to acquire. The diffusion baselines instead are trained on our environment and behavior data and, wherever architecturally compatible, receive the same $120$-dimensional conditioning, each retaining its own method-specific backbone and inference procedure, so that comparisons isolate the generative mechanism or test-time guidance rather than the observation space. Even with this extra supervision, none of these baselines matches CDO.

\textbf{Offline learning.} Multi-task Decision Transformer (MTDT) \cite{chen2021decision}, Multi-task Prompt Decision Transformer (PromptDT) \cite{xu2022prompting}, Multi-task Conservative Q-Learning (MTCQL) \cite{kumar2020conservative}, and Multi-task Implicit Q-Learning (MTIQL) \cite{kostrikov2021offline}.

\textbf{Diffusion-based methods.} NoMaD \cite{sridhar2024nomad}, the mapless diffusion trajectory generator DTG \cite{liang2024dtg}, the noise-conditioned mixture-of-denoising-experts policy MoDE \cite{reuss2025mode}, and two representative diffusion motion planners that inject collision cost gradients during test-time sampling, Motion Planning Diffusion (MPD) \cite{carvalho2023motion} and its ensemble-of-costs extension EDMP \cite{saha2024edmp}. We further compare against Factorized Diffusion Policy (FDP) \cite{liu2026factorizeddiffusionpolicy}, a modular multi-task diffusion policy that decomposes the action distribution into several diffusion components and composes them at inference through an observation-conditioned router with continuous score aggregation rather than discrete expert selection; for a fair comparison we build its components on our shared decoder backbone and provide it the same state, local-map, and goal conditioning.

\textbf{Online RL.} Besides a pure DDPG \cite{lillicrap2015continuous} agent handling all three sub-tasks, we add the stronger off-policy Soft Actor-Critic (SAC) \cite{haarnoja2018soft} and a multi-task routing variant, Soft-Modularization \cite{yang2020multi}, which softly combines shared policy modules through a learned router.

\textbf{Hierarchical RL.} Besides CHiRP \cite{nayyar2025autonomous}, which autonomously invents reusable options for continual hierarchical control, we compare against two canonical goal-conditioned hierarchies, HIRO \cite{nachum2018data} and HAC \cite{levy2019learning}, in which a high-level controller periodically proposes subgoals to a low-level policy. The online RL agents share the $120$-dimensional observation and receive no task labels. Among the hierarchical agents, HIRO and HAC augment the low-level observation with the manager subgoal, and CHiRP reads a privileged low-dimensional state assembled from internal environment fields rather than the shared observation.

Table~\ref{tab:baseline-hparams} summarizes the architecture, training settings, and adaptation of each baseline. EDMP reuses the MPD prior at inference and differs only in its six-margin candidate ensemble.

\subsection{Behavioral Analysis}
\label{app:behavior}

\textbf{Where the blending signal comes from.} Since every training fragment is single-task, the reconstruction term $\mathcal{L}_{\text{reco}}$ gives no direct supervision for blended behavior. The ambiguity gate (Eq.~\eqref{eq:ambiguity}) activates the entropy floor where the operator's own mixing weights are contested, with a small top-two margin or a high sensitivity to small perturbations of the conditioning; such transition-like states are absent from single-task fragments. The resulting multi-objective behavior is thus an inductive bias, which we evaluate on held-out interleaved episodes.

\textbf{Reading the rollout figure.} In Fig.~\ref{fig:cdo-rollout}, each snapshot of the top row overlays the agent and its time-colored path, the dynamic ball and its trajectory, the static obstacles, the current goal, and the instantaneous mixing weights $\boldsymbol{\alpha}$ as an inset. The bottom panel plots $\boldsymbol{\alpha}(t)$ over the whole episode, where background bands mark the ground-truth task phase (Explore, Navigate, Avoid), which CDO never observes, uncolored gaps denote blend windows, and dashed lines mark the six successful goal reaches.

\textbf{Towards-direction ratio.} The ratio TR of Eq.~\eqref{eq:tr} is computed over the $T$ dynamic-obstacle avoidance steps of an episode. Setting $\mathbf{r}_t=\mathbf{g}_t$, the vector from the agent to the discovered goal, yields TR-G, and setting $\mathbf{r}_t=\mathbf{f}_t$, the vector to the nearest valid unexplored frontier, yields TR-E, which is measured before the goal is discovered. Both are averaged over seeds. Table~\ref{tab:tgr} reports the full breakdown.

\begin{table}[t]
\centering
\begin{tabular}{lcc}
\toprule
\textbf{Variant} & \textbf{TR-E $\uparrow$} & \textbf{TR-G $\uparrow$} \\
\midrule
no\_cdo     & $0.673 \pm 0.048$ & $0.568 \pm 0.003$ \\
uniform     & $0.739 \pm 0.026$ & $0.586 \pm 0.002$ \\
CDO (full)  & $\mathbf{0.953 \pm 0.018}$ & $\mathbf{0.763 \pm 0.018}$ \\
\bottomrule
\end{tabular}
\caption{Cross-task coupling during avoidance (mean $\pm$ std over 5 seeds). Best in bold.}
\label{tab:tgr}
\end{table}

\subsection{Selective Modulation Ablation}
\label{app:selective}
We train four controls that touch only the selectivity terms (Eq.~\eqref{eq:cdo-reg}), dropping the entropy floor (\texttt{no\_floor}), the commitment term (\texttt{no\_commit}), or both (\texttt{no\_selectivity}), or ungating them by replacing the ambiguity gate with its dataset-mean constant (\texttt{uncond.\ gate}). Every control loses success count and raises static collisions relative to the full model (Table~\ref{tab:selective-ablation}); ungating the terms (SC $3.46$) is no better than dropping them entirely (SC $3.46$), while the full ambiguity-gated model reaches SC $3.96$, showing that the state-dependent gating, not the added regularizers, drives the gain.

\begin{table}[t]
\centering
\resizebox{\columnwidth}{!}{%
\begin{tabular}{lccccc}
\toprule
\textbf{Variant} & \textbf{SR(\%)$\uparrow$} & \textbf{SC$\uparrow$} & \textbf{Static(\%)$\downarrow$} & \textbf{Dyn(\%)$\downarrow$} & \textbf{Energy$\downarrow$} \\
\midrule
no\_floor        & 94.0 $\pm$ 2.0 & 3.72 $\pm$ 0.38 & 3.8 $\pm$ 1.1 & 2.8 $\pm$ 1.0 & 26.4 $\pm$ 0.3 \\
no\_commit       & 93.6 $\pm$ 0.8 & 3.62 $\pm$ 0.19 & 4.1 $\pm$ 0.4 & 2.8 $\pm$ 0.7 & 26.0 $\pm$ 0.6 \\
no\_selectivity  & 93.4 $\pm$ 2.3 & 3.46 $\pm$ 0.04 & 5.2 $\pm$ 2.4 & \textbf{1.8 $\pm$ 0.3} & 25.7 $\pm$ 0.3 \\
uncond.\ gate    & 93.9 $\pm$ 1.1 & 3.46 $\pm$ 0.05 & 4.0 $\pm$ 0.8 & 2.5 $\pm$ 0.8 & 25.9 $\pm$ 0.2 \\
CDO (full)       & \textbf{94.9 $\pm$ 1.3} & \textbf{3.96 $\pm$ 0.21} & \textbf{3.4 $\pm$ 1.5} & 2.0 $\pm$ 0.8 & 25.7 $\pm$ 0.5 \\
\bottomrule
\end{tabular}%
}
\caption{Ablation of the selective, ambiguity-gated modulation (anchor Standard cell, mean $\pm$ std over 5 seeds). Best in bold.}
\label{tab:selective-ablation}
\end{table}

\subsection{Per-Family Comparison}
\label{app:perfamily}
Among the diffusion baselines, the strongest, EDMP (SC $3.61$) and MPD (SC $3.35$), remain clearly behind CDO, and EDMP's success comes with $16.0\%$ static collisions from its test-time cost guidance, showing that composing behaviors through externally specified objectives is weaker than learning the composition in conditioning space. The token- and switch-based families reinforce this, as the model-free online-RL agents and the hierarchical agents that train a single network under conflicting per-task gradients collapse below SC $0.15$, while even the strongest hierarchical baseline CHiRP (SC $1.96$), which instead switches among frozen per-task experts and therefore avoids that interference, trails CDO by a wide margin, consistent with our thesis that a discrete switch cannot blend objectives in the contested states where CDO operates.

\subsection{Out-of-Distribution Robustness}
\label{app:ood}
This section expands the OOD robustness study summarized in the main text. Starting from the in-distribution setting (one static obstacle and a single non-refreshing dynamic obstacle that disappears at the boundary), we stress the policy along three axes, (A) the static-obstacle count ($1\!\to\!4$), (B) the dynamic-obstacle respawn frequency (none, every 100 steps, every 50 steps, or immediate, with one static obstacle), and (C) both jointly along a difficulty ladder (1obs+none, 2obs+100, 3obs+50, 4obs+immediate). Each resulting cell is evaluated over 5 seeds $\times$ 50 episodes under the raw-policy protocol, and at every operating point we compare the full operator against the same \texttt{no\_cdo} and \texttt{uniform} controls used in the causal ablation.

\begin{figure}[t]
  \centering
  \includegraphics[width=\columnwidth]{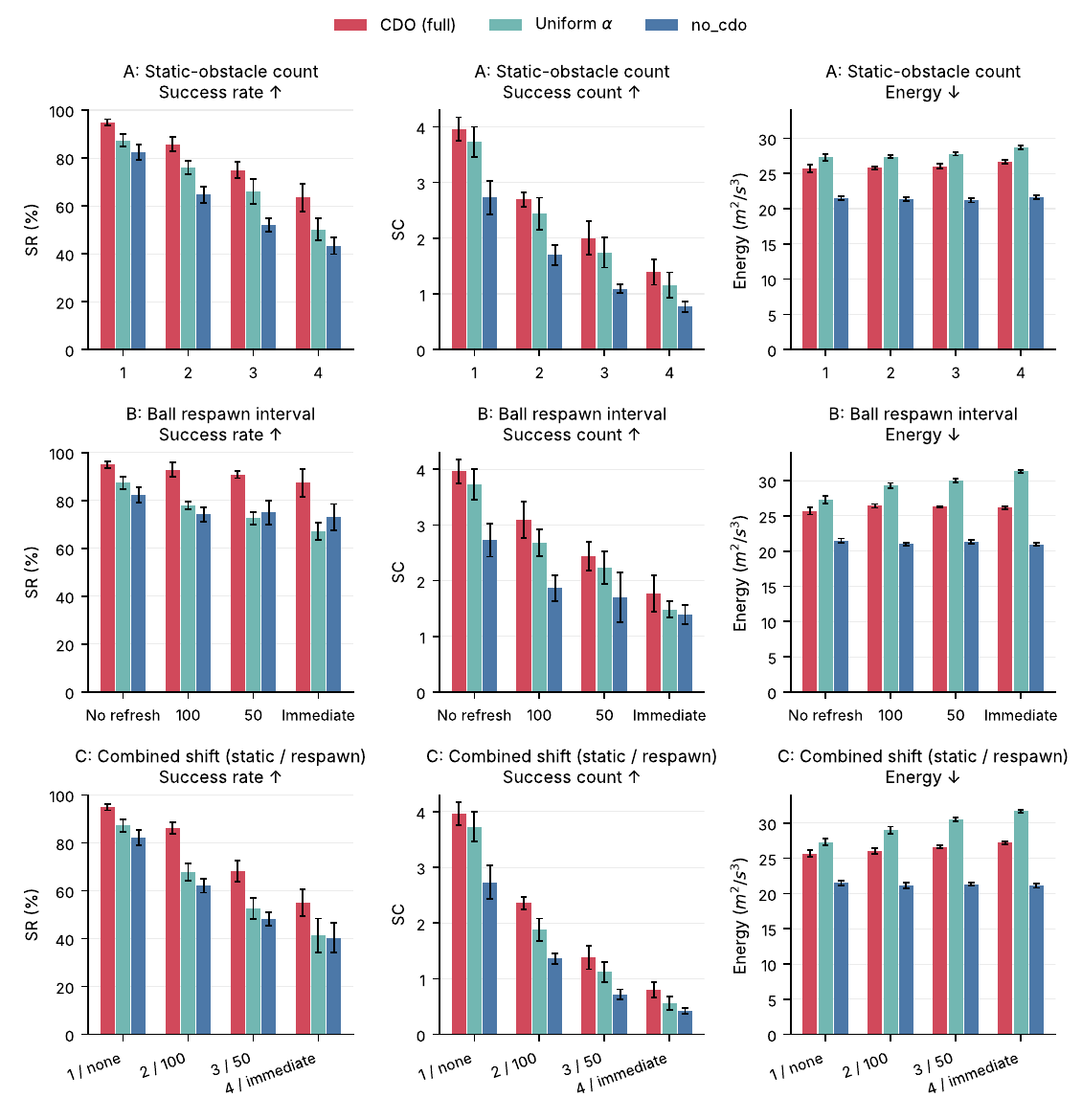}
  \caption{Out-of-distribution robustness as an ablation contrast. Grouped bars compare CDO (full) against the \texttt{no\_cdo} and \texttt{uniform} controls across three difficulty axes, (Row A) static-obstacle count ($1/2/3/4$), (Row B) dynamic-obstacle respawn interval (none, 100, 50, immediate, with one static obstacle), and (Row C) a combined ladder ($1$/none, $2/100$, $3/50$, $4/$immediate), and three metrics (SR$\uparrow$, SC$\uparrow$, Energy$\downarrow$). Bars are means and error bars are $\pm$std over 5 seeds. Energy in m$^2$/s$^3$.}
  \label{fig:ood-3x3-supp}
\end{figure}

As shown in Figure~\ref{fig:ood-3x3-supp}, CDO degrades gracefully and retains the best success rate and success count against both controls along all three axes; it also has the lowest static and dynamic collision rates in every cell. Averaged over the ten distinct cells, the full operator improves success rate by $+18.4$ points relative to \texttt{no\_cdo} and by $+14.1$ points relative to \texttt{uniform}. The margin is larger in every shifted cell than in the Standard cell, with CDO retaining $87.4\%$ success under immediate dynamic respawn against $73.0\%$ (\texttt{no\_cdo}) and $67.2\%$ (\texttt{uniform}), indicating that the learned deformation sustains robustness under out-of-distribution conditions. As in the causal ablation, energy is not a quantity on which the full operator is expected to dominate, since the lower energy of \texttt{no\_cdo} reflects fewer goals reached rather than better trajectories.

\textbf{Baseline comparison out of distribution.} Beyond the control ablation above, we benchmark CDO against the strongest external baselines under the same OOD stress. Table~\ref{tab:ood-baselines} reports the Medium and Hard cells over 5 seeds $\times$ 50 episodes, with the \texttt{no\_cdo} and \texttt{uniform} controls carried over from the causal ablation (Table~\ref{tab:causal}) for reference. CDO attains the highest success rate in both cells together with the lowest static and dynamic collision rates, and it outperforms both same-backbone controls on success rate, success count, and collision rates. The only baseline that exceeds CDO on raw success count is EDMP, but it does so with roughly $1.2$ to $2\times$ CDO's collision rates, as its test-time cost guidance drives aggressively toward goals, reaching more of them while crashing far more often, whereas CDO reaches goals safely. The success-rate margin holds at both difficulty levels, with CDO ahead of every baseline by at least $9$ points in each cell.

\begin{table}[t]
\centering
\resizebox{\columnwidth}{!}{%
\begin{tabular}{llccccc}
\toprule
\textbf{Cell} & \textbf{Method} & \textbf{SR(\%)$\uparrow$} & \textbf{SC$\uparrow$} & \textbf{Static(\%)$\downarrow$} & \textbf{Dyn(\%)$\downarrow$} & \textbf{Energy$\downarrow$} \\
\midrule
\multirow{7}{*}{Medium}
& CDO (full) & \textbf{68.3 $\pm$ 4.4} & 1.38 $\pm$ 0.21 & \textbf{26.9 $\pm$ 4.6} & \textbf{9.5 $\pm$ 3.0} & 26.6 $\pm$ 0.2 \\
& EDMP       & 52.8 $\pm$ 2.5 & \textbf{1.66 $\pm$ 0.17} & 38.4 $\pm$ 2.8 & 18.5 $\pm$ 3.9 & 23.4 $\pm$ 0.3 \\
& MoDE       & 38.7 $\pm$ 2.8 & 0.93 $\pm$ 0.11 & 57.8 $\pm$ 3.5 & 19.7 $\pm$ 2.2 & 21.9 $\pm$ 0.0 \\
& FDP        & 58.5 $\pm$ 8.7 & 1.10 $\pm$ 0.27 & 35.1 $\pm$ 8.0 & 19.2 $\pm$ 5.6 & 39.2 $\pm$ 0.0 \\
& CHiRP      & 50.6 $\pm$ 6.4 & 0.68 $\pm$ 0.16 & 43.9 $\pm$ 8.4 & 20.1 $\pm$ 4.5 & 21.7 $\pm$ 0.2 \\
& no\_cdo    & 48.2 $\pm$ 2.9 & 0.72 $\pm$ 0.09 & 48.3 $\pm$ 4.9 & 14.9 $\pm$ 3.8 & 21.3 $\pm$ 0.2 \\
& uniform    & 52.6 $\pm$ 4.5 & 1.12 $\pm$ 0.18 & 41.5 $\pm$ 4.5 & 22.2 $\pm$ 3.9 & 30.5 $\pm$ 0.3 \\
\midrule
\multirow{7}{*}{Hard}
& CDO (full) & \textbf{55.0 $\pm$ 5.6} & 0.80 $\pm$ 0.14 & \textbf{39.9 $\pm$ 5.6} & \textbf{15.6 $\pm$ 3.4} & 27.2 $\pm$ 0.2 \\
& EDMP       & 45.6 $\pm$ 2.3 & \textbf{1.15 $\pm$ 0.06} & 46.1 $\pm$ 1.9 & 26.5 $\pm$ 2.6 & 23.5 $\pm$ 0.2 \\
& MoDE       & 30.2 $\pm$ 7.2 & 0.51 $\pm$ 0.12 & 66.6 $\pm$ 8.1 & 29.0 $\pm$ 4.3 & 21.9 $\pm$ 0.4 \\
& FDP        & 44.5 $\pm$ 6.4 & 0.58 $\pm$ 0.14 & 45.8 $\pm$ 5.8 & 27.6 $\pm$ 5.1 & 39.2 $\pm$ 0.1 \\
& CHiRP      & 38.5 $\pm$ 8.7 & 0.32 $\pm$ 0.09 & 55.0 $\pm$ 5.9 & 37.9 $\pm$ 6.1 & 22.2 $\pm$ 0.4 \\
& no\_cdo    & 40.4 $\pm$ 6.1 & 0.42 $\pm$ 0.05 & 57.8 $\pm$ 5.3 & 23.7 $\pm$ 1.9 & 21.1 $\pm$ 0.3 \\
& uniform    & 41.3 $\pm$ 7.1 & 0.56 $\pm$ 0.12 & 53.4 $\pm$ 6.7 & 26.9 $\pm$ 5.0 & 31.7 $\pm$ 0.2 \\
\bottomrule
\end{tabular}%
}
\caption{Out-of-distribution baseline comparison at the Medium and Hard cells (mean $\pm$ std over 5 seeds $\times$ 50 episodes). Best per cell in bold; energy is left unbolded as it tracks how much the policy moves. The \texttt{no\_cdo} and \texttt{uniform} rows are the same-backbone controls from Table~\ref{tab:causal}.}
\label{tab:ood-baselines}
\end{table}

\section{Additional Controls and Diagnostics}
\label{app:extra}

\subsection{Joint-Objective Metrics}
\label{app:joint}
The towards-direction ratio measures alignment, not whether the agent actually makes progress while staying safe. We therefore add two event-level metrics. A near-obstacle event is a maximal run of consecutive steps within an episode during which the agent is within $0.50$\,m (center distance) of the dynamic obstacle or within $0.45$\,m of a static obstacle. An event is safe if it contains no collision and the minimum surface clearance stays non-negative. $J_G$ is the percentage of near-obstacle events with a fixed goal that are safe and reduce the distance to that goal by more than $0.05$\,m, and $J_E$ is the corresponding percentage of near-obstacle exploration events that are safe and increase the explored coverage. On the Standard cell (5 seeds $\times$ 50 episodes, as in Table~\ref{tab:causal}), the full operator reaches $J_G = 62.7 \pm 6.4\%$ and $J_E = 79.4 \pm 1.0\%$, against $56.6 \pm 3.9\%$ and $63.6 \pm 5.5\%$ for \texttt{uniform} and $42.8 \pm 6.8\%$ and $61.7 \pm 4.2\%$ for \texttt{no\_cdo}.

\subsection{Independently Trained Conditioning Controls}
\label{app:controls}
To separate the operator from simpler ways of modulating the conditioning, we train four controls with the same backbone, training budget, and capacity (an MLP compensates for parameter differences). \emph{Plain} replaces CDO with an MLP conditioner; \emph{FiLM} predicts a scale and bias directly from the context; \emph{Hard-selection} applies a single basis per state; and \emph{Soft bridge} blends the bases with the same losses as Hard-selection but without ambiguity gating. CDO attains the highest mean on every metric (Table~\ref{tab:controls}). Soft mixing closes much of the success-rate gap but none of the joint-objective gap ($J_G$ $45.3$ vs.\ $62.7$, $J_E$ $62.3$ vs.\ $79.4$), which suggests that the ambiguity-gated selectivity, not mixing alone, drives joint-objective satisfaction.

\begin{table}[t]
\centering
\small
\setlength{\tabcolsep}{2.5pt}
\begin{tabular}{lcccc}
\toprule
\textbf{Method} & \textbf{SR(\%)$\uparrow$} & \textbf{SC$\uparrow$} & \textbf{$J_G$(\%)$\uparrow$} & \textbf{$J_E$(\%)$\uparrow$} \\
\midrule
Plain          & 82.1 $\pm$ 1.4 & 3.10 $\pm$ 0.35 & 47.1 $\pm$ 1.7 & 64.3 $\pm$ 4.3 \\
FiLM           & 81.5 $\pm$ 2.3 & 3.02 $\pm$ 0.42 & 45.9 $\pm$ 3.9 & 65.2 $\pm$ 1.5 \\
Hard-selection & 83.0 $\pm$ 1.8 & 3.16 $\pm$ 0.16 & 46.0 $\pm$ 3.0 & 63.5 $\pm$ 3.3 \\
Soft bridge    & 92.9 $\pm$ 0.8 & 3.48 $\pm$ 0.20 & 45.3 $\pm$ 3.1 & 62.3 $\pm$ 2.3 \\
CDO (full)     & \textbf{94.9 $\pm$ 1.3} & \textbf{3.96 $\pm$ 0.21} & \textbf{62.7 $\pm$ 6.4} & \textbf{79.4 $\pm$ 1.0} \\
\bottomrule
\end{tabular}
\caption{Independently trained conditioning controls on the Standard cell (mean $\pm$ std). Best in bold.}
\label{tab:controls}
\end{table}

\subsection{Token-Conditioned Policies}
\label{app:token}
As a controlled task-switching counterpart, we train token-conditioned diffusion policies with the same observations, backbone, capacity, and budget, conditioned either on the ground-truth task phase (GT) or on the phase predicted by the probe of Appendix~\ref{app:probe} (Pred). Even the GT-token policy trails CDO in all three cells (Table~\ref{tab:token}), suggesting that a discrete phase token favors phase-specific responses over flexible blending.

\begin{table}[!htb]
\centering
\small
\begin{tabular}{llcc}
\toprule
\textbf{Cell} & \textbf{Method} & \textbf{SR(\%)$\uparrow$} & \textbf{SC$\uparrow$} \\
\midrule
\multirow{3}{*}{Standard} & GT token   & 83.0 $\pm$ 0.9 & 3.21 $\pm$ 0.18 \\
                          & Pred token & 80.9 $\pm$ 1.0 & 3.01 $\pm$ 0.24 \\
                          & CDO (full) & \textbf{94.9 $\pm$ 1.3} & \textbf{3.96 $\pm$ 0.21} \\
\midrule
\multirow{3}{*}{Medium}   & GT token   & 52.7 $\pm$ 4.4 & 1.07 $\pm$ 0.07 \\
                          & Pred token & 45.6 $\pm$ 2.0 & 0.92 $\pm$ 0.00 \\
                          & CDO (full) & \textbf{68.3 $\pm$ 4.4} & \textbf{1.38 $\pm$ 0.21} \\
\midrule
\multirow{3}{*}{Hard}     & GT token   & 42.5 $\pm$ 4.0 & 0.57 $\pm$ 0.13 \\
                          & Pred token & 39.2 $\pm$ 3.2 & 0.47 $\pm$ 0.04 \\
                          & CDO (full) & \textbf{55.0 $\pm$ 5.6} & \textbf{0.80 $\pm$ 0.14} \\
\bottomrule
\end{tabular}
\caption{Token-conditioned diffusion policies against CDO (mean $\pm$ std). Best per cell in bold.}
\label{tab:token}
\end{table}

\subsection{Task-Phase Probe}
\label{app:probe}
To gauge how much task information the raw observation carries, we train an MLP probe that predicts the ground-truth task phase (navigation, avoidance, or exploration) from the $120$-dimensional condition. Over three training seeds it reaches $97.23 \pm 0.11\%$ balanced accuracy. The task phase is therefore largely recoverable from the observation.

\end{document}